\pdfoutput=1
\documentclass[11pt]{article}

\usepackage[preprint]{coling}

\usepackage{times}
\usepackage{latexsym}
\usepackage[T1]{fontenc}
\usepackage[utf8]{inputenc}
\usepackage{microtype}
\usepackage{inconsolata}

\usepackage{graphicx}
\usepackage{amsmath}
\usepackage{amssymb}
\usepackage{algorithm}
\usepackage{algorithmic}
\usepackage{booktabs}
\usepackage{multirow}
\usepackage{placeins}
\usepackage{float}
\usepackage{tikz}
\usepackage{pgfplots}
\usetikzlibrary{shapes.geometric, arrows.meta, positioning, fit, backgrounds}

\newcommand{\lcLoopBeforeLlama}{63.6}
\newcommand{\lcLoopAfterLlama}{73.6}
\newcommand{\lcLoopDeltaLlama}{+10.0}
\newcommand{\lcLoopWinLlama}{67.8}
\newcommand{\lcLoopLoseLlama}{29.5}
\newcommand{\lcSentFiveKDeltaLlama}{$-$10.5}

\newcommand{\lcAgOneKDeltaLlama}{$-$3.0}
\newcommand{\lcAgOneKWinLlama}{54.2}

\newcommand{\lcSentHundredKDeltaLlama}{+0.9}
\newcommand{\lcSentHundredKWinLlama}{62.8}

\newcommand{\lcSentTenKDeltaLlama}{+26.3}

\newcommand{\lcKappaLlama}{0.71}
\newcommand{\lcLoopBeforeGlm}{58.0}
\newcommand{\lcLoopAfterGlm}{67.9}
\newcommand{\lcLoopDeltaGlm}{+9.9}
\newcommand{\lcLoopWinGlm}{63.2}
\newcommand{\lcLoopLoseGlm}{25.5}
\newcommand{\lcSentFiveKDeltaGlm}{$-$11.5}

\newcommand{\lcAgOneKDeltaGlm}{+14.0}
\newcommand{\lcAgOneKWinGlm}{50.0}

\newcommand{\lcSentHundredKDeltaGlm}{$-$1.7}
\newcommand{\lcSentHundredKWinGlm}{59.1}

\newcommand{\lcSentTenKDeltaGlm}{+23.0}

\newcommand{\lcKappaGlm}{0.72}
\newcommand{\lcKappaN}{3{,}506}
\newcommand{\lcNAll}{7{,}300}
\newcommand{\lcNLoop}{5{,}700}
\newcommand{\lcNRuns}{15}
\newcommand{\lcNRunsLoop}{11}
\newcommand{\lcNRunsNoLoop}{4}
\newcommand{\lcMaxP}{7\times 10^{-10}}

\title{ATLAS --- Actionable Topic Learning At Scale: Distilling LLM Expertise into Actionable Insights}

\author{Jay Desai \\
  Amazon \And
  Srinivasan H. Sengamedu \\
  Amazon}

\begin{document}

\maketitle

\begin{abstract}
Practitioners across domains---healthcare, legal, finance, customer analytics---need topic models matched to their vocabulary and granularity, yet unsupervised methods produce generic labels while labeling every document with an LLM is expensive and non-deterministic. We present ATLAS, a system that combines unsupervised clustering with iterative LLM-guided refinement and distills the result into a compact, reusable T5 classifier. Three LLM-based components improve label quality through active learning, raising LLM-judged label accuracy (agreement with the labeling LLM, Claude 3.7 Sonnet \citep{anthropic2025claude37}) by +17.7 percentage points over the initial unsupervised baseline (Mid-level resolution; 14 experiment configurations on 3 datasets, 1K--100K documents). Two judges from other model families, rating held-out documents before and after refinement, find a pooled gain of about 10 points where the loop ran, but not in every run. Inference is 71--213$\times$ cheaper than per-document LLM labeling (5M-document figures are projections; Table~\ref{tab:cost_comparison}) and deterministic for a fixed model. At its finest resolution ATLAS finds nearly 10$\times$ more topics than TnT-LLM (77 vs 8 per dataset-scale configuration) at comparable per-topic actionability and coherence; its higher Topic Actionability Score (6.17 vs 5.38, $p{<}0.001$) comes from granularity, which matters for analysts who need specific issues rather than broad categories. The system processes 500K well-structured documents in under an hour with sub-linear scaling; noisy short-text domains require longer but still converge at sufficient scale. Domain-customization features are supported but not evaluated.
\end{abstract}

\section{Introduction}

Automated topic modeling promises to extract themes from large text collections, yet unsupervised methods like BERTopic \citep{grootendorst2022bertopic} produce noisy, generic labels that miss the domain-specific nuances practitioners need. A healthcare analyst needs topics like ``adverse drug reactions in elderly patients,'' not ``medical issues''. LLMs can supply this expert judgment, but applying them to every document makes cost scale linearly with corpus size, and their non-deterministic outputs prevent consistent labeling across batches.

We present ATLAS, which uses LLMs as \textit{expert guides} during a training phase rather than as inference engines: unsupervised topic modeling gives a starting point that is improved through active learning with LLM guidance, and a compact, reusable classifier learns the refined labels. Phase 1 (BERTopic plus LLM-generated labels) is a standard step, as the BERTopic library also supports LLM-generated topic labels\footnote{\url{https://maartengr.github.io/BERTopic/getting_started/representation/llm.html}}; our contribution is the iterative refinement loop distilled into a reusable open-vocabulary classifier, plus a cost analysis. Throughout, \emph{accuracy} means \textbf{LLM-judged label accuracy}: the share of sampled documents whose predicted label the labeling LLM (Claude 3.7 Sonnet) judges appropriate. It measures agreement with the labeling LLM (distillation fidelity), not agreement with humans or gold labels; real customer data has no gold labels, so an LLM judge stands in for a domain expert. The judged sample is held out: it is never LLM-corrected and never retrained on. Because the loop stops once judged accuracy reaches the user-set threshold (70\%), converged runs end near 70\% by design.

\textbf{Customization.} ATLAS supports domain context, terminology preferences, seed labels, a configurable accuracy threshold, and multi-resolution output (Subtopics, Mid-level, High-level from one run; Mid-level and High-level are coarser views that group subtopics into higher-level categories for users who prefer fewer topics, with Mid-level the finer of the two). These customization features and drift handling are \textbf{supported, not evaluated}: no experiment here varies them, and the suggested 70--80\%+ threshold range is guidance, not tested; all experiments use 70\%.

\subsection{Key Contributions}

\begin{enumerate}
    \item \textbf{Quality improvement framework}: three LLM-based components refine labels through active learning, raising LLM-judged label accuracy by +17.7 percentage points (pp) on average over the Phase 1 baseline (Mid-level resolution). An independent check with two judges from other model families finds a pooled gain of \lcLoopDeltaLlama{} / \lcLoopDeltaGlm{} pp where the loop ran, not in every run (Sec.~\ref{sec:loop_check}).

    \item \textbf{Efficient reusable inference}: a compact T5 classifier trained on LLM-validated labels gives deterministic, reusable inference 71--213$\times$ cheaper than per-document LLM labeling (Sec.~\ref{sec:cost}).

    \item \textbf{Empirical validation}: 15 experiments on 3 datasets (1K--500K documents), 14 with Phase 1 baselines (1K--100K), with multi-LLM and human evaluation of topic quality: nearly 10$\times$ finer topics at per-topic quality comparable to TnT-LLM.
\end{enumerate}

\begin{figure*}[t]
\centering
\includegraphics[width=0.72\textwidth]{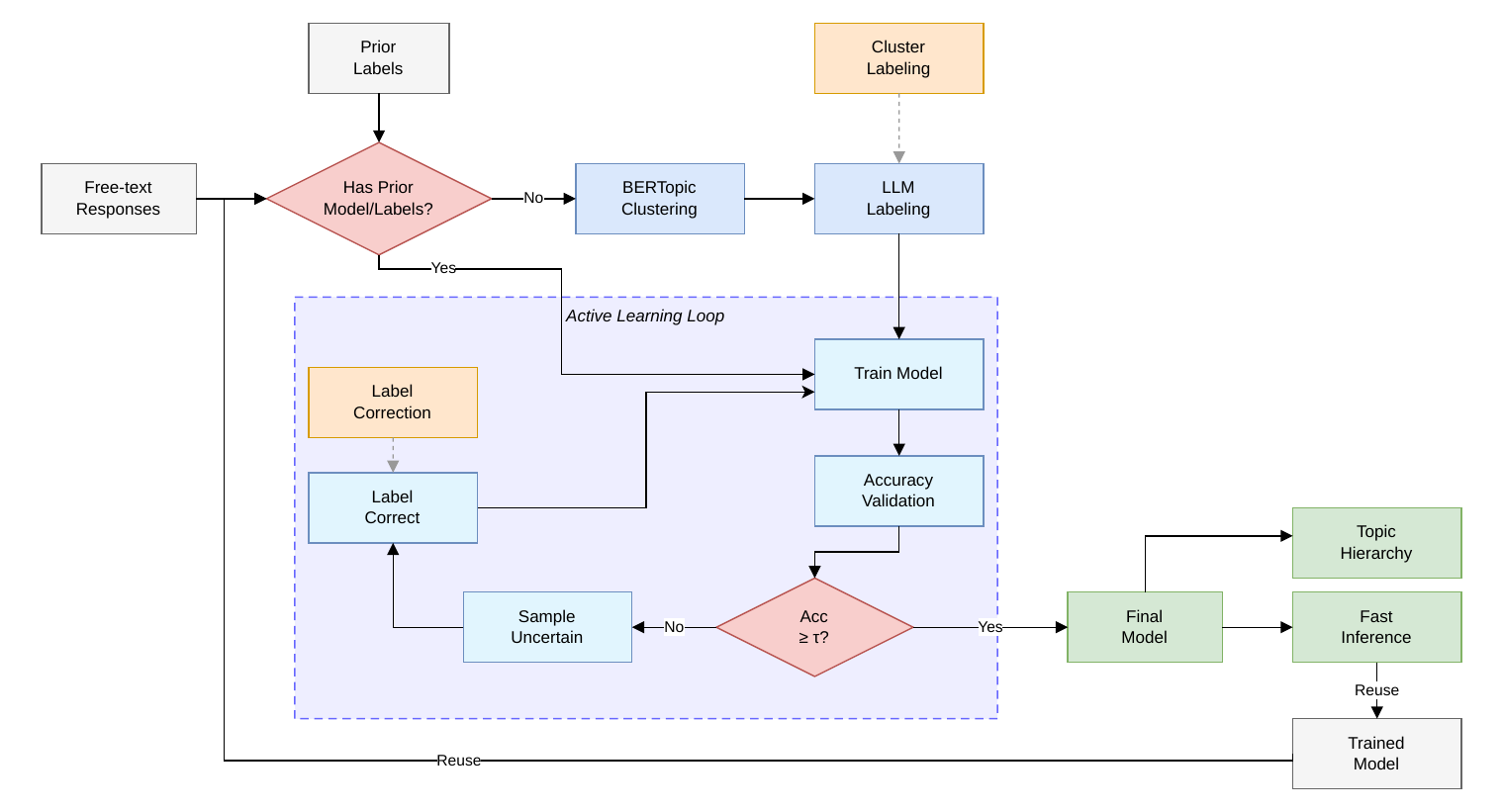}
\caption{ATLAS system architecture showing BERTopic clustering, LLM labeling, and the iterative active learning refinement loop.}
\label{fig:architecture}
\end{figure*}

\section{Related Work}

Traditional methods like LDA \citep{blei2003latent} established probabilistic topic discovery. Neural methods including BERTopic \citep{grootendorst2022bertopic} and Top2Vec \citep{angelov2020top2vec} leverage transformer embeddings but still produce labels requiring refinement. Hierarchical approaches such as hLDA \citep{blei2010hlda} and nested HDP \citep{paisley2015nested} discover multi-level structures but face scalability challenges. Semi-supervised neural topic models add guidance: KDSTM \citep{xu2023kdstm} steers topics with a few labeled documents through knowledge distillation and optimal transport, and S2vNTM \citep{xu2023s2vntm} with a few seed keywords. JADS \citep{guo2024jads} discovers aspects in multi-topic text and summarizes them in one self-supervised step. ATLAS requires neither labeled documents nor seed keywords; an LLM provides the guidance.

Several systems integrate LLMs into topic modeling. TopicGPT \citep{pham2024topicgpt} uses prompt-based topic generation but requires LLM inference for every document. ClusterLLM \citep{zhang2023clusterllm} tunes embedding spaces via LLM similarity judgments. TnT-LLM \citep{wang2024tntllm}, methodologically closest to ATLAS, induces taxonomies and distills into classifiers but performs \emph{one-shot} classifier distillation, with no iterative label correction or convergence validation. LITA \citep{chang2024lita} iteratively refines topic assignments per document rather than training a reusable classifier. LLooM \citep{lam2024lloom} synthesizes higher-level concepts from text interactively. Related work also explores LLM-guided topic refinement for short texts \citep{nguyen2024topic_refinement}, and concurrent work explores LLM-assisted topic reduction for BERTopic \citep{janssens2025llm_bertopic} via merging (more in Appendix~\ref{app:related}). ATLAS instead structures refinement as an explicit active-learning loop that trains a reusable classifier, extending the LLM-to-classifier paradigm of PGKD \citep{palo2024pgkd} and EvoKD \citep{liu2024evokd} to unsupervised topic discovery with open-vocabulary labels. \citet{luccioli2025budget} likewise use uncertainty-based active learning to choose which documents an LLM teacher labels for a small student classifier, but for a given set of classes; ATLAS starts from unsupervised clusters and can add labels during correction. LLM-generated labels can train classifiers \citep{pangakis2024knowledge_distillation}; active learning \citep{settles2009active, rouzegar2024llm_active} and weak supervision \citep{ratner2017snorkel} are the foundations that ATLAS extends by using an LLM as the oracle. LLM-as-judge evaluation \citep{zheng2024llm_judge, wang2023llm_evaluator} informs our accuracy validation, and its known biases (self-enhancement, circularity) are discussed in Limitations and Appendix~\ref{app:semantic_accuracy}.

\section{System Design}

ATLAS clusters with BERTopic, then refines labels with three LLM-based components and a compact classifier (Figure~\ref{fig:architecture}). \textbf{Cluster Labeling} assigns initial labels to clusters, using domain context and preferred terminology when provided. \textbf{Accuracy Validation} judges model predictions on a randomly sampled, held-out set of documents (a single vote in all our experiments; majority voting is supported but was not used). \textbf{Label Correction} re-examines the lowest-confidence documents, correcting misclassifications and discovering missed subtopics.

\textbf{Phase 1: Noisy initial labeling.} Documents are clustered with BERTopic \citep{grootendorst2022bertopic} using default settings (all-MiniLM-L6-v2 embeddings \citep{reimers2019sentence}, UMAP \citep{mcinnes2018umap}, HDBSCAN \citep{campello2013hdbscan}); oversized clusters ($>$30\% of the corpus) are recursively subdivided. Cluster Labeling then labels clusters sequentially: for each cluster the LLM sees five representative documents, the BERTopic keywords, and all labels assigned so far, and reuses an existing label if one fits. This split-then-merge mechanism consolidates clusters that subdivision over-split. $\ell_0$ gives every document the LLM label of its cluster.

\textbf{Phase 2: Iterative quality refinement.} A compact T5 model is trained on the current labels and predicts labels for all documents (Eq.~\ref{eq:train}). Accuracy Validation judges its predictions on a random sample $V$ drawn once and held out: documents in $V$ are never LLM-corrected and never retrained on ($D$ excludes $V$). If judged accuracy is below the threshold, Label Correction takes the $N$ lowest-confidence documents $S_t$ (mean token probability; Appendix~\ref{app:semantic_accuracy}) from the unlabeled pool $U_t$ and the LLM relabels them (Eq.~\ref{eq:correct}); all other labels are kept:
\begin{equation}
M_t = \text{Train}(D, \ell_t) \label{eq:train}
\end{equation}
\begin{equation}
\ell_{t+1}(x) = \begin{cases} \text{Label-Correct}(x) & x \in S_t \\ \ell_t(x) & \text{otherwise} \end{cases} \label{eq:correct}
\end{equation}
Here $M_t$ is trained on all pairs $(x, \ell_t(x))$ and $S_t$ is the set of $N$ lowest-confidence documents under $M_t$ in $U_t$. The loop (Algorithm~\ref{alg:atlas}) ends when judged accuracy reaches the threshold or the unlabeled pool is exhausted; a plateau-based stopping rule is future work. Well-structured corpora typically converge in 1--7 iterations; noisy short text may need 10+ (Appendix~\ref{app:experimental_results}).

\textbf{Phase 3 (optional): hierarchy.} One non-iterative LLM step groups the Phase 2 topics into a configurable number of categories (default 10), giving Subtopics, Mid-level and High-level views from one run (AG News 5K: 105 subtopics, 27 mid-level, 9 high-level topics, excluding the noise topic; Appendix~\ref{app:hierarchical}). It is an add-on: Phase 2 labels are the primary output. At the coarse level TAS is comparable to TnT-LLM's (High-level 5.12 vs 5.38); ATLAS adds value at the finer levels.

\begin{algorithm}[t]
\caption{ATLAS quality refinement}
\label{alg:atlas}
\small
\begin{algorithmic}[1]
\STATE \textbf{Input:} documents $D$, threshold $\theta$; \textbf{Output:} model $M$, labels $\ell$, hierarchy $H$
\STATE $V \leftarrow$ random held-out sample of $D$ (never corrected, never trained on)
\STATE $C \leftarrow \text{BERTopic}(D)$; $\ell_0 \leftarrow \text{LLM-Label}(C)$ \hfill // Phase 1
\STATE $t \leftarrow 0$; $U_0 \leftarrow D \setminus V$
\REPEAT
    \STATE $M_t \leftarrow \text{Train}(D, \ell_t)$
    \STATE $A_t \leftarrow \text{Validate}(M_t, V)$ \hfill // LLM-judged
    \IF{$A_t < \theta$}
        \STATE $S_t \leftarrow \text{LowestConfidence}(M_t, U_t, N)$
        \STATE $\ell_{t+1} \leftarrow \ell_t$ overridden by $\text{Label-Correct}$ on $S_t$
        \STATE $U_{t+1} \leftarrow U_t \setminus S_t$; $t \leftarrow t + 1$
    \ENDIF
\UNTIL{$A_t \geq \theta$ \textbf{or} $U_t = \varnothing$}
\STATE $H \leftarrow \text{LLM-Merge}(\ell_t)$ \hfill // Phase 3 (optional)
\RETURN $M_t, \ell_t, H$
\end{algorithmic}
\end{algorithm}

\section{Implementation}

ATLAS runs in one Docker container for interactive and batch use. The pipeline LLM (labeling, validation, correction) is Claude 3.7 Sonnet. The classifier is T5-base \citep{raffel2020t5} pretrained on Wikipedia document-to-title generation (given article text, predict the title). A sequence-to-sequence model gives open-vocabulary labels and adapts as new subtopics emerge during correction, without architecture changes (hyperparameters in Appendix~\ref{app:parameters}). Label Correction supplies the existing label vocabulary as context (reuse a label or propose a new one), and greedy T5 decoding (temperature 0) makes inference deterministic for a fixed trained model; stability of the full pipeline across reruns, which includes LLM calls, was not measured. T5 inputs are truncated at 128 tokens; our three corpora are short texts (tweets, abstracts, news).

\section{Quality Improvement Results}

\subsection{Comparison to Baseline Approaches}

We compare the full pipeline against \textbf{BERTopic} with default hyperparameters (all-MiniLM-L6-v2, UMAP $n\_neighbors{=}15$, HDBSCAN $min\_cluster\_size{=}10$, no fine-tuning); \textbf{ATLAS without Active Learning} (Phase 1 only: BERTopic clustering, LLM labeling, T5 training); and \textbf{TnT-LLM} \citep{wang2024tntllm}. Full accuracy results are in Appendix~\ref{app:baseline_comparison}.

\textbf{Reading the accuracy numbers.} Accuracy is LLM-judged label accuracy: whether the labeling LLM finds the T5 label appropriate for a held-out document given the label set (Appendix~\ref{app:semantic_accuracy}). It is agreement with the labeling LLM, with no human check, and each method is judged against its own label set. The loop stops at the user-set 70\% threshold (used in all experiments), so converged runs end near it by design; the number shows how well T5 learned the LLM's labels, not topic quality (Sec.~\ref{sec:granularity}).

Phase 1 (clustering, LLM labeling, T5 training, inference) raises accuracy from BERTopic's 36.0\% to 60.5\%, and iterative refinement adds +17.7pp (60.5\% $\rightarrow$ 78.2\%). The 78.2\% is at Mid-level resolution, where the label set is smaller than after Phase 1 (topic counts in Table~\ref{tab:baseline_comparison}), and TnT-LLM's higher 90.3\% is over 6--11 broad categories. ATLAS trades judged accuracy for granularity (5--64 topics per run, and one for Sentiment140 1K, vs 6--11) that enables drill-down; users can raise the threshold when coarser, higher-accuracy categories are preferred.

\subsection{Experimental Results}

We ran 15 experiments on 3 datasets---AG News \citep{zhang2015agnews} (news, 4 categories), DBpedia \citep{lehmann2015dbpedia} (Wikipedia abstracts, 14 categories), and Sentiment140 \citep{go2009sentiment140} (Twitter, binary sentiment)---at 1K to 500K documents; 14 have Phase 1 baselines (1K--100K) and underlie the averages below. Full results are in Appendix~\ref{app:experimental_results}.

\textbf{Accuracy.} Refinement raises LLM-judged accuracy by +17.7pp on average over the 14 configurations with Phase 1 baselines. DBpedia reached 70--90\%. Sentiment140 1K collapses to a single topic, so its accuracy is not informative; at 5K and 10K the loop exhausted its unlabeled pool before reaching 70\% (63.5\% and 58.3\%; Appendix~\ref{app:experimental_results}), while 50K and 100K converged at 71.0\% and 70.1\%.

\textbf{Scalability.} Well-structured corpora scale sub-linearly (1K in 3.6--10.2 minutes, 500K in 58 minutes); noisy Sentiment140 100K needed 9.7 hours and 33 iterations.

\textbf{Gold labels.} TnT-LLM leads ARI on AG News and DBpedia (66.2\% vs 54.0\% for ATLAS High-level; Appendix~\ref{app:gold_label}), whose gold classes are broad.

\subsection{Independent Check of the Refinement Loop}
\label{sec:loop_check}

Judged accuracy comes from the labeling LLM itself, so it cannot show alone that the loop improves labels. We re-judged the held-out random sample of each of \lcNRuns{} runs (\lcNAll{} documents; never corrected or retrained on) with two judges from model families other than the labeler, Llama 4 Maverick \citep{meta2024llama4} and GLM 5 \citep{zai2025glm5}, at temperature 0. Each judge receives the pipeline's own accuracy prompt verbatim, one document and label at a time, and is not told whether the label is the Phase-1 prediction (before) or the final one (after); a second, pairwise judgment (random order, changed labels only) asks which label fits better. The judges agree with the pipeline judge (Cohen's $\kappa$ = \lcKappaLlama{} / \lcKappaGlm{} on the \lcKappaN{} rows where the pipeline-judged label is the final label). Where the loop ran (\lcNRunsLoop{} of \lcNRuns{} runs; \lcNRunsNoLoop{} passed the first accuracy check, so no label changed), pooled accuracy rises from \lcLoopBeforeLlama\% to \lcLoopAfterLlama\% (Llama) and from \lcLoopBeforeGlm\% to \lcLoopAfterGlm\% (GLM), and the final label wins \lcLoopWinLlama\% / \lcLoopWinGlm\% of pairwise comparisons against \lcLoopLoseLlama\% / \lcLoopLoseGlm\% for the Phase-1 label (Table~\ref{tab:loop_check}).

\begin{table}[t]
\centering
\footnotesize
\setlength{\tabcolsep}{2.5pt}
\begin{tabular}{lrlrrrr}
\toprule
Scope (runs) & $n$ & Judge & Bef. & Aft. & $\Delta$ & A/B win \\
\midrule
AG News (4) & 1{,}100 & Llama & 59.4 & 73.8 & +14.5 & 68.1/27.8 \\
 &  & GLM & 53.8 & 70.0 & +16.2 & 65.2/23.4 \\
DBpedia (3) & 2{,}600 & Llama & 63.3 & 71.2 & +7.9 & 71.4/24.5 \\
 &  & GLM & 63.2 & 71.5 & +8.3 & 64.6/24.2 \\
Sent140 (4) & 2{,}000 & Llama & 66.4 & 76.7 & +10.3 & 65.8/32.8 \\
 &  & GLM & 53.6 & 62.1 & +8.6 & 61.6/27.1 \\
\midrule
Overall (11) & 5{,}700 & Llama & 63.6 & 73.6 & +10.0 & 67.8/29.5 \\
 &  & GLM & 58.0 & 67.9 & +9.9 & 63.2/25.5 \\
\bottomrule
\end{tabular}
\caption{Independent before/after check (judges: Llama 4 Maverick, GLM 5) on held-out documents of the runs in Table~\ref{tab:experimental_results} where the loop ran. Bef./Aft. = accuracy (\%) of the Phase-1 / final label; $\Delta$ is computed before rounding. A/B win = \% of pairwise comparisons (changed labels only) won by the final (A) or Phase-1 (B) label; the rest are ties. AG News 100K, an additional run not in Table~\ref{tab:experimental_results} (see Table~\ref{tab:loop_check_full}), is excluded from pooled rows. 4 runs passed the first accuracy check, labels unchanged; see App.~\ref{app:loop_check}.}
\label{tab:loop_check}
\end{table}

The gain is not uniform (per-run results in Appendix~\ref{app:loop_check}). Sentiment140 5K, the non-converged run whose unlabeled pool was exhausted (Appendix~\ref{app:experimental_results}), \emph{drops} by about 11 pp under both judges (\lcSentFiveKDeltaLlama{} / \lcSentFiveKDeltaGlm{} pp) and is near parity pairwise; Sentiment140 10K, also non-converged, gained \lcSentTenKDeltaLlama{} / \lcSentTenKDeltaGlm{} pp. AG News 1K is mixed (\lcAgOneKDeltaLlama{} / \lcAgOneKDeltaGlm{} pp; the final label wins only \lcAgOneKWinLlama\% / \lcAgOneKWinGlm\% of comparisons). Sentiment140 100K is flat pointwise (\lcSentHundredKDeltaLlama{} / \lcSentHundredKDeltaGlm{} pp), though the pairwise comparison still favors the final label (\lcSentHundredKWinLlama\% / \lcSentHundredKWinGlm\%). Both judges are LLMs and the baseline is the Phase-1 prediction, so this shows that the loop moves labels in a direction other LLMs prefer; it is not a human check.

\section{Cost-Efficiency Analysis}
\label{sec:cost}

ATLAS costs comprise one-time LLM-guided training (LLM API calls plus T5 fine-tuning) and negligible recurring inference (Table~\ref{tab:cost_comparison}). For a 10K dataset, training costs \$36 (\$27 LLM API + \$9 GPU compute). The 5M-document figures are projections, not experiments (our largest run is 500K): ATLAS trains on a 100K sample (\$185), then applies the model via T5 inference (\$26), totaling \$211, which is 71--213$\times$ cheaper than \emph{per-document LLM labeling} with one or three votes. This is also how Appendix~\ref{app:llm_calls} models TnT-LLM. TnT-LLM's design can also distill its LLM labels into a classifier, which is cheap at inference but fixed to the taxonomy generated at the start; ATLAS targets the case where labels must keep evolving, as its open-vocabulary T5 keeps adding and refining labels during correction. Table~\ref{tab:llm_calls} compares LLM calls: ATLAS needs more calls at small scale and on noisy text (AG News 10K: 674 vs 502; Sentiment140 100K: 8,601 vs 5,002) and fewer at scale on well-structured text (AG News 100K: 2,116 vs 5,002; DBpedia 100K: 100 vs 5,002). All costs are estimates (hardware: Appendix~\ref{app:hardware}).

\begin{table}[t]
\centering
\footnotesize
\setlength{\tabcolsep}{5pt}
\begin{tabular}{lrrr}
\toprule
Approach & 10K & 100K & 5M (proj.) \\
\midrule
\textbf{ATLAS, 8$\times$V100} & & & \\
\quad Training & \$36 & \$175 & \$185 \\
\quad Inference & \$0.23 & \$0.71 & \$26 \\
\quad \textbf{Total} & \textbf{\$36} & \textbf{\$176} & \textbf{\$211} \\
\textbf{ATLAS, 8$\times$A100} & & & \\
\quad Training & \$32 & \$155 & \$164 \\
\quad Inference & \$0.12 & \$0.38 & \$14 \\
\quad \textbf{Total} & \textbf{\$32} & \textbf{\$155} & \textbf{\$178} \\
\midrule
Direct LLM, 1 vote & \$30 & \$300 & \$15,000 \\
Direct LLM, 3 votes & \$90 & \$900 & \$45,000 \\
\bottomrule
\end{tabular}
\caption{Cost comparison: ATLAS vs per-document LLM labeling. Training is one-time; later batches cost only the Inference rows. The 5M column is a projection (largest experiment: 500K); there ATLAS is 71--213$\times$ cheaper than per-document LLM labeling. Direct-LLM rows assume Claude 3.7 Sonnet list pricing (\$3 / \$15 per 1M input / output tokens, about \$0.003 per document), the model ATLAS's own calls also use, and apply to these rows only. ATLAS: 8$\times$V100 (\$24.48/hr) or 8$\times$A100 (\$32.77/hr). Subsequent batches and full breakdown: Appendix~\ref{app:cost_full}.}
\label{tab:cost_comparison}
\end{table}

Break-even occurs at the second batch. For recurring analysis (5M documents monthly, projected), ATLAS costs \$497/year versus \$180K--540K/year for direct LLM. The trained model is reused for new same-domain data and resumes active learning if accuracy drops (drift handling: supported, not evaluated; Appendix~\ref{app:concept_drift}).

\begin{figure*}[t]
\centering
\includegraphics[width=0.64\textwidth]{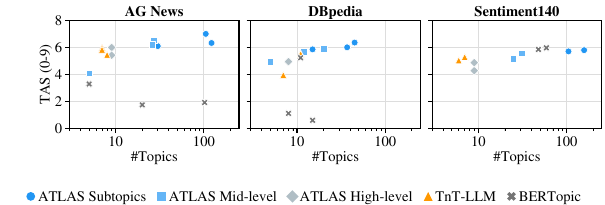}
\caption{Topic Actionability Score vs.\ number of topics; each point is one method at one scale. ATLAS Subtopics (blue circles) has the most topics in all 8 configurations, a higher TAS than TnT-LLM in all 8, and the highest TAS in 6; on Sentiment140, BERTopic (48 / 59 topics, TAS 5.86 / 5.98) edges ATLAS Subtopics (105 / 158 topics, 5.72 / 5.81). Per-dataset results in Appendix~\ref{app:multi_llm_detailed}.}
\label{fig:tas_comparison}
\end{figure*}

\section{Granularity and Actionability Analysis}
\label{sec:granularity}

\textbf{Supported claim.} ATLAS yields comparable per-topic quality at finer granularity; whether finer topics are better depends on the use case. It targets analysts who need specific, actionable issues, for whom broad categories group distinct problems and hide what needs attention; users who need fewer than 10 coarse categories may prefer TnT-LLM's taxonomy-driven approach. Baseline comparisons are limited to $\leq$10K documents.

We evaluated 1,144 topics (noise topics excluded) across 8 dataset-scale configurations (AG News and DBpedia at 1K/5K/10K, Sentiment140 at 5K/10K) and 5 methods with a multi-LLM panel (3 prompt variations per dimension, 9 evaluations per topic per dimension). Each topic is scored on three 0--3 dimensions---\textbf{Granularity} (how specific), \textbf{Actionability} (whether analysts can track and act on it), and \textbf{Coherence} (internal consistency)---summed to a Topic Actionability Score (TAS, 0--9). ATLAS Subtopics, Mid-level, and High-level are three resolutions of a single run, not independent methods; Subtopics is our primary configuration. The evaluator LLMs (Claude Sonnet 4.6 \citep{anthropic2024claude}, Llama 4 Maverick \citep{meta2024llama4}, GLM 5 \citep{zai2025glm5}) include two of three from model families other than the labeler (settings in Appendix~\ref{app:tas_prompts}). Two choices may favor ATLAS and we disclose them: one of the three granularity prompts says that small, focused topics are valuable (Appendix~\ref{app:tas_prompts}), and topics are shown through 50 documents that are ATLAS's highest-confidence documents but the baselines' first 50 assigned documents. TnT-LLM's LLM classification gives no per-document confidence, and BERTopic stores only three representative documents per topic (a fixed library limit; it describes them as an approximation), so the baselines use their first 50 assigned documents while ATLAS's T5 gives a confidence per document. All prompts show these documents; we did not test the effect of this difference (Limitations).

\textbf{Key results} (Figure~\ref{fig:tas_comparison}): ATLAS finds nearly 10$\times$ more topics than TnT-LLM (77 vs 8 per configuration) with TAS $6.17 \pm 1.24$ vs $5.38 \pm 1.22$ (Mann-Whitney $p{<}0.001$, Cohen's $d{=}0.65$; bootstrap 95\% CI for the difference $[+0.45, +1.13]$). The tests pool topics (617 vs 64) as independent (Appendix~\ref{app:significance}); per configuration, ATLAS Subtopics has a higher TAS than TnT-LLM in all 8 and the highest of all methods in 6 (Appendix~\ref{app:multi_llm_detailed}). ATLAS Subtopics vs TnT-LLM was our pre-specified comparison; the other tests are exploratory. The advantage comes from granularity ($d{=}1.49$); actionability and coherence show no significant difference ($p{=}0.10$ and $p{=}0.14$). At matched topic counts, ATLAS High-level (8.8 topics, TAS 5.12) and TnT-LLM (8.0 topics, 5.38) are comparable. ATLAS clearly outperforms BERTopic (TAS $3.59 \pm 2.58$), except on short noisy Sentiment140, where BERTopic's keyword-based labels are competitive. Each topic's score averages 9 evaluations (3 LLMs $\times$ 3 prompts); Krippendorff's $\alpha$ treats each of these 9 combinations as a rater over topics and is 0.62 (actionability), 0.53 (coherence), 0.45 (granularity).

\subsection{Human Validation}
\label{sec:human_validation}

Absolute Likert ratings of topic quality have low agreement \citep{hoyle2021automated, chang2009reading}, so beyond per-topic ratings we ran task-based preference studies with crowdworkers on a public platform (protocol in Appendix~\ref{app:human_validation}; 5 workers per item for the preference studies, majority vote). Per-topic human ratings of ATLAS Subtopics and TnT-LLM are statistically indistinguishable (4.47 vs 4.46, $p{=}0.88$; 600 topics, 3 workers each), and on flat topic-list actionability the two are equally preferred (4/8 each; ATLAS gets 52.5\% of votes). On \emph{emerging-issue detection}, the core use case for granularity, ATLAS is preferred in 5/8 datasets (60\% of votes) in the 3-way comparison and in 7/8 head-to-head against TnT-LLM (77.5\% of votes), because its specific topics (e.g., ``Bird Flu Outbreak,'' 8 docs) surface issues buried in broad labels (e.g., ``Health \& Medicine,'' 900 docs). The workers are crowdworkers, not domain analysts (drill-down example: Appendix~\ref{app:drilldown}). This is consistent with LLM judges correlating better with human topic judgments than NPMI \citep{stammbach2023revisiting}, and with panels of diverse LLM judges reducing single-judge bias \citep{verga2024replacing}.

\section{Conclusion}

ATLAS uses LLMs as expert guides rather than inference engines. Its refinement loop, distilled into a reusable T5 classifier, improves labels as judged by the labeling LLM and, in an independent check with two other-family judges, in aggregate though not in every run; it offers inference orders of magnitude cheaper than per-document LLM labeling (projected at 5M documents), deterministic inference for a fixed model, and finer topics at comparable per-topic quality for analysts who need specific issues. Customization features are supported but not evaluated.

\section*{Limitations}
\label{sec:limitations}

\textbf{Accuracy and the refinement loop.} Judged accuracy is agreement with the labeling LLM (Claude 3.7 Sonnet), which also corrects labels and decides when to stop; it has no human check, converged runs end near the 70\% threshold by design, and the label set shrinks during refinement in every row of Table~\ref{tab:baseline_comparison}, with each method judged against its own label set. The independent check (Sec.~\ref{sec:loop_check}) partly addresses this, but its judges are also LLMs, it compares against the Phase-1 prediction, and it shows no gain in some runs (Sentiment140 5K: a drop; AG News 1K and Sentiment140 100K: mixed or flat). Accuracy validation inside the loop used a single vote to manage cost (TAS uses 9 evaluations per topic); majority voting is supported but was not used. The loop stops at the threshold or when the unlabeled pool is exhausted; a plateau-based stopping rule is future work.

\textbf{Gold labels.} Gold-label clustering metrics do not use the judge: ATLAS High-level reaches 84.0\% purity, confirming quality at the coarse level while quantifying the accuracy-granularity tradeoff, but they cover only AG News and DBpedia and reward matching broad classes (Appendix~\ref{app:gold_label}).

\textbf{Topic-quality evaluation.} TAS uses LLMs to judge topics produced by LLM-guided refinement, validated against human preference judgments (Sec.~\ref{sec:human_validation}) from crowdworkers rather than domain analysts. Significance tests pool topics as independent. Document selection differs across methods (ATLAS: its 50 highest-confidence documents; baselines: first 50 assigned documents, since TnT-LLM gives no per-document confidence and BERTopic stores only three representative documents) and one granularity prompt states that small, focused topics are valuable; we did not test whether either choice changes the scores. We evaluate coherence with LLM judgment rather than NPMI \citep{roder2015coherence}, which measures word-level co-occurrence and is not directly comparable across methods that produce document-level labels.

\textbf{Baselines.} We do not compare against TopicGPT \citep{pham2024topicgpt}, which requires LLM inference for every document and shares the cost profile of direct LLM classification (comparison is future work), ClusterLLM \citep{zhang2023clusterllm}, whose clusters have no labels for TAS, LITA \citep{chang2024lita}, which needs user-provided seed words, or LLooM \citep{lam2024lloom}, an interactive concept-synthesis tool outside our batch setting. We did not run TnT-LLM at larger taxonomy sizes (it produced 6--11 topics) nor its classifier-distillation variant, and its cost is modeled as per-document labeling.

\textbf{Scope.} We evaluated only public benchmarks (news, encyclopedic text, noisy short text) because customer data is confidential; their gold classes are broad, so gold metrics check mainly the coarse level, and the results do not cover other domains or long documents (T5 inputs are truncated at 128 tokens). ATLAS is in internal use for topic analysis; details are confidential and no deployment evidence is reported. Customization features and drift handling are not evaluated. Sub-linear scaling holds for well-structured corpora (500K in 58 min) but degrades for noisy short text (Sentiment140 100K: 9.7 hours). Determinism refers to greedy T5 decoding with a fixed model; full-pipeline stability across reruns was not measured. The 5M-document costs are projections.

\textbf{Classifier and sampling.} Uncertainty sampling uses mean token-level generation probability, which may be miscalibrated for open-vocabulary generation; sequence-level entropy or margin sampling could be better calibrated. Lowest-confidence-first sampling without topic balancing may over-sample frequent topics and degrade tail-topic recall. The T5 classifier inherits biases from its Wikipedia pretraining and from LLM-generated labels; deployments should include bias auditing for the domain.

\section*{Ethical Considerations}

\textbf{Human studies.} Our human validation used a managed commercial crowdsourcing platform. The tasks involved only judging the quality and specificity of automatically generated topic labels over publicly available benchmark text; no personally identifiable information was collected, and no sensitive or private data was shown to workers. The studies posed minimal risk and used only public datasets, so no additional institutional review was required.

\textbf{Data and models.} All evaluation datasets (AG News, DBpedia, Sentiment140) are publicly available standard benchmarks; the Sentiment140 corpus consists of public tweets and may contain incidental personal references inherent to the source data, which we use only in aggregate for topic discovery. The T5 classifier and the LLM evaluators inherit biases from their pretraining data and LLM-generated labels; topic models deployed on sensitive domains (e.g., healthcare, finance) should include domain-appropriate bias auditing and retain human oversight rather than acting autonomously. We follow the ACL Code of Ethics.

\FloatBarrier
\bibliography{references}

\appendix

\section{System Capabilities}

The ATLAS system addresses common text analysis challenges through several key capabilities:

\textbf{Input Flexibility}: Process new data from scratch, start with existing labels, or leverage previously trained models to reduce costs and ensure consistency across analyses.

\textbf{Topic Discovery}: Automatically identify topics and subtopics without predefined categories, create multi-level hierarchies from specific subtopics to broad themes, and generate concise summaries.

\textbf{Efficiency Features}: Focus verification on boundary cases, apply trained models to millions of entries efficiently, ensure terminological consistency, and continuously refine through iterative improvement.

\textbf{Integration and Control}: Incorporate domain context through natural language, guide toward preferred terminology, customize component prompts, enable optional human review, and maintain process transparency through detailed state tracking. These customization features are supported but not evaluated in this paper.

\subsection{Domain Examples and Customization Dimensions}
\label{app:customization}

\textbf{Domain examples.} A healthcare analyst needs topics like ``adverse drug reactions in elderly patients,'' not ``medical issues''; a financial compliance team needs ``insider trading patterns'' rather than ``business news.'' Different domains require different granularity levels, different terminology, and different topic structures---yet generalist topic models cannot accommodate these needs without substantial manual intervention.

\textbf{Customization dimensions (supported, not evaluated).} ATLAS supports domain adaptation along multiple axes without code changes: (a) \textit{domain context injection}---natural language descriptions (e.g., ``healthcare adverse events'' or ``financial regulatory compliance'') guide all LLM components toward domain-appropriate labels; (b) \textit{terminology preferences}---practitioners specify preferred vocabulary that the LLM labeling components respect; (c) \textit{accuracy threshold tuning}---configurable from 70\% (exploratory, more topics) to 80\%+ (production, fewer topics) depending on the use case (guidance, not tested; all experiments use 70\%); (d) \textit{multi-resolution output}---a single training run produces Subtopics, Mid-level, and High-level views; (e) \textit{seed labels}---users can bootstrap from an existing taxonomy rather than starting from scratch. Except for multi-resolution output, none of these is varied in any experiment of this paper.

\subsection{Extended Motivation}

LLMs can provide expert-level semantic judgment, but applying them to millions of documents is expensive, non-deterministic, and impractical for production environments requiring consistent results across batches. The key challenge is to leverage the efficiency of unsupervised clustering while achieving the quality and domain-customization that typically require manual expert review. LLMs offer a promising solution---they can act as domain experts providing semantic understanding and contextual judgment. However, direct LLM application introduces two fundamental problems: (1) computational cost that scales linearly with corpus size, and (2) non-deterministic outputs that prevent consistent labeling across batches. Every new batch of data requires repeated LLM inference, making direct application impractical for production environments. ATLAS addresses this through LLM-guided quality refinement: rather than using LLMs as inference engines for every document, it employs them as \textit{expert guides} during a training phase, refining labels that are then learned by a compact, reusable classifier. The system uses unsupervised topic modeling output as an initial starting point, systematically improved through active learning with LLMs serving as expert guides.

\subsection{Component and Implementation Details}
\label{app:components}

\textbf{Components.} The Cluster Labeling component processes cluster centroids and representative samples to generate semantically meaningful labels. The Accuracy Validation component assesses model prediction quality through LLM-based semantic evaluation on randomly sampled documents (a single vote in all experiments; majority voting is supported but was not used). The Label Correction component refines uncertain predictions by re-examining low-confidence documents, discovering missed subtopics and correcting misclassifications; it focuses on boundary cases where the model exhibits lowest confidence, maximizing the value of each LLM call.

\textbf{Phase 1.} Oversized clusters ($>$30\% of the corpus) are recursively subdivided to prevent catch-all topics. If an existing label fits, the LLM reuses it, naturally consolidating semantically similar clusters that were split during subdivision. This split-then-merge mechanism balances granularity: aggressive subdivision prevents catch-all topics, while LLM-driven label reuse prevents over-fragmentation. An optional third phase performs hierarchical organization (Appendix~\ref{app:hierarchical}).

\textbf{Implementation.} ATLAS integrates components in a unified Docker container: all-MiniLM-L6-v2 embeddings, UMAP + HDBSCAN clustering, LLM API, PyTorch/Transformers classification, and interactive visualization, supporting both interactive and batch-processing modes. The classifier is T5-base \citep{raffel2020t5} pretrained on Wikipedia English document-to-title generation (given article text, predict the title), teaching the model to extract core topics. The choice of sequence-to-sequence over discriminative classification enables (1) open-vocabulary labels with no predefined label set, (2) generation of new topic labels not seen during training, and (3) seamless adaptation as new subtopics emerge during label correction without architecture changes. Label consistency is maintained two ways: the Label Correction component supplies the existing label vocabulary as context---reusing a label if one fits, else proposing a new one to capture fine-grained topics missed during initial clustering---and T5 inference uses greedy decoding (temperature=0) for deterministic outputs that prevent drift across batches. The generative architecture handles these new labels without architecture changes or retraining from scratch. For datasets over 100K documents, the system trains on a 20K topic-modeling sample, then applies the model to the full set via batch inference (128--2048 docs/batch).

\textbf{Baseline ablation.} The multi-resolution comparison between ATLAS Subtopics, Mid-level, and High-level variants (Sec.~\ref{sec:granularity}) further ablates the effect of hierarchical consolidation on topic quality. The configurable accuracy threshold (70\% in experiments) yields higher topic actionability scores: ATLAS trades judged accuracy for granularity that enables drill-down analysis, and users can raise the threshold based on their time and cost budgets when coarser, higher-accuracy categorization is preferred.

\section{Extended Related Work}
\label{app:related}

Knowledge distillation has been applied to transfer topic knowledge between models, a principle ATLAS builds on by training a compact classifier on LLM-validated labels. Our work accepts unsupervised output as a useful but imperfect starting point for LLM-guided refinement. Related work also explores LLM-guided topic refinement for short texts \citep{nguyen2024topic_refinement}, and concurrent work explores LLM-assisted topic reduction for BERTopic \citep{janssens2025llm_bertopic} via merging. Recent work validates LLM-generated labels for training classifiers \citep{pangakis2024knowledge_distillation}, supporting our LLM-guided label refinement approach. Active learning \citep{settles2009active, rouzegar2024llm_active} and weak supervision \citep{ratner2017snorkel} provide foundational methodologies that ATLAS extends by using LLMs as the expert oracle. LLM-as-judge evaluation \citep{zheng2024llm_judge, wang2023llm_evaluator} informs our accuracy validation approach; its known biases (self-enhancement, circularity) are discussed in Limitations and Appendix~\ref{app:semantic_accuracy}.

\section{Implementation Parameters}
\label{app:parameters}

\begin{table}[H]
\centering
\scalebox{0.82}{
\footnotesize
\begin{tabular}{lc}
\toprule
\textbf{Parameter} & \textbf{Value} \\
\midrule
\multicolumn{2}{l}{\textit{BERTopic Clustering (Phase 1)}} \\
Embedding Model & all-MiniLM \\
Embedding Dim. & 384 \\
UMAP Components & 5 \\
Min Cluster Size & 10 \\
Sampling Strategy & (20K, 100K) \\
\midrule
\multicolumn{2}{l}{\textit{Active Learning \& T5 Training}} \\
Accuracy Threshold & 0.70 \\
N-Votes & 1\textsuperscript{*} \\
Train Batch Size & 64 \\
Infer. Batch Size & 128--2048 \\
Training Epochs & 5 \\
Learning Rate & 0.001 \\
Models to Keep & 2 \\
Parallel Pool Size & 50 \\
\midrule
\multicolumn{2}{l}{\textit{LLM Labeling Settings}} \\
LLM Temperature & 0.1 \\
Max Tokens & 4000 \\
Max Retries & 10 \\
Large Cluster Thresh. & 0.30 \\
Max Subdivision Depth & 5 \\
\bottomrule
\end{tabular}}
\caption{Key implementation parameters. \textsuperscript{*}Single vote used in all experiments to manage cost; majority voting is supported but was not used.}
\label{tab:parameters}
\end{table}

\textbf{Training Configuration}: Cross-entropy loss with label smoothing (0.1), AdamW optimizer with weight decay (0.01), learning rate $1 \times 10^{-3}$ with linear warmup (10\% of steps), 5 epochs per iteration with early stopping (patience 2). Greedy decoding with temperature=0 ensures deterministic inference. Fixed random seeds across PyTorch, NumPy, and Python for reproducibility.

\textbf{Reproducibility.} All three benchmark datasets are publicly available and cited (AG News, DBpedia, Sentiment140). Core hyperparameters appear in Table~\ref{tab:parameters}; component prompts in Appendix~\ref{app:semantic_accuracy}. Experiments use Python~3.11 with \texttt{bertopic}~0.16, \texttt{umap-learn}~0.5, \texttt{hdbscan}~0.8, \texttt{sentence-transformers}~2.x, \texttt{transformers}~4.x, and \texttt{torch}~2.x, with fixed random seeds (42) across PyTorch, NumPy, and Python. The T5 classifier is initialized from a T5-base checkpoint pretrained on English Wikipedia document-to-title generation. For datasets exceeding 100K documents, topic modeling uses a 20K random sample (seed~42); the trained model is then applied to the full corpus via batch inference.

\section{LLM-Judged Label Accuracy and Uncertainty Sampling}
\label{app:semantic_accuracy}

\subsection{Validation Prompt and Rubric}

The Accuracy Validation Component (the pipeline LLM, Claude 3.7 Sonnet) evaluates whether model predictions are semantically correct, on a random sample held out from the loop that is never LLM-corrected and never retrained on, using the following prompt:

\begin{quote}
\small
\texttt{Given the following document and predicted topic label, evaluate whether the label accurately captures the main subject of the document.}

\texttt{Document: [document\_text]}

\texttt{Predicted Label: [predicted\_label]}

\texttt{Available Labels: [list of all topic labels]}

\texttt{Respond with ONLY "correct" or "incorrect" based on whether the predicted label is the most appropriate choice from the available labels for this document.}
\end{quote}

A prediction is marked \textbf{correct} if the label captures the document's primary topic and would be reasonable for a human annotator. Only clear misclassifications are marked \textbf{incorrect}. Documents near topic boundaries are treated permissively: if the predicted label is a reasonable choice (even if not the only one), it is marked correct.

\subsection{Core Component Prompts}

The Cluster Labeling and Label Correction components use representative prompts shown below. Prompts are simplified for exposition; production prompts include additional domain context and formatting instructions.

\textbf{Cluster Labeling Prompt} (assigns initial labels to topic clusters):

\begin{quote}
\small
\texttt{Given the following representative documents from a text cluster, assign a concise, descriptive topic label.}

\texttt{Documents: [doc1], [doc2], ..., [doc5]}

\texttt{Previously assigned labels in this corpus: [label1, label2, ...]}

\texttt{If an existing label accurately describes this cluster, reuse it. Otherwise, create a new descriptive label (2--5 words). Respond with ONLY the topic label.}
\end{quote}

\textbf{Label Correction Prompt} (refines uncertain predictions):

\begin{quote}
\small
\texttt{Given the following document and its predicted topic label, determine if the label is correct.}

\texttt{Document: [document\_text]}

\texttt{Predicted Label: [predicted\_label]}

\texttt{Available Labels: [list of all current labels]}

\texttt{If the predicted label is incorrect, select the most appropriate label from the available labels. If no existing label fits, propose a new label. Respond with the correct label only.}
\end{quote}

\subsection{LLM-as-Judge Limitations}

Using LLMs as evaluators introduces biases \citep{zheng2024llm_judge, wang2023llm_evaluator}: \textbf{self-enhancement bias} (the same LLM generates, corrects, and validates labels), \textbf{position bias} (label order affects judgments), and \textbf{circularity} (accuracy may reflect LLM preference alignment rather than objective quality, and the loop stops once judged accuracy reaches the threshold). Our experiments used a single vote and consistent prompts; majority voting is supported for production but was not used, so these biases are not mitigated by voting. Users should interpret accuracy as \textit{LLM-judged label accuracy}, i.e., agreement with the labeling LLM (distillation fidelity). The independent check of Sec.~\ref{sec:loop_check} uses judges from other model families, but no human check of judged accuracy has been done.

\subsection{Confidence Computation}

Since ATLAS uses a generative model, confidence is computed as the mean token-level generation probability:
\begin{equation}
\text{conf}(x_i) = \frac{1}{T} \sum_{t=1}^{T} P(y_t \mid y_{<t}, x_i)
\end{equation}
where $T$ is the number of generated tokens. Token log-probabilities are obtained via HuggingFace \texttt{compute\_transition\_scores} and exponentiated. The system uses \textbf{lowest-confidence-first} uncertainty sampling, selecting the $N$ documents with lowest confidence for LLM correction. Validation uses random sampling for unbiased accuracy estimates.

\textbf{Limitations}: Lowest-confidence-first sampling without topic balancing may over-sample frequent topics whose decision boundaries are broader, potentially degrading recall on rare topics. Stratified uncertainty sampling (selecting the lowest-confidence document per topic) or diversity-aware acquisition functions could address this but are not implemented. Generative confidence via mean token probabilities may not perfectly correlate with classification uncertainty; temperature scaling or conformal prediction methods could provide better-calibrated estimates.

\section{Experimental Configuration}
\label{app:experimental_config}

\begin{table}[H]
\centering
\scalebox{0.82}{
\footnotesize
\begin{tabular}{rrrrrr}
\toprule
Size & Label & Accuracy & Min & Target & High \\
     & Correct & Sample & Cluster & Topics & Level \\
\midrule
1K & 200 & 100 & 5 & 10 & 10 \\
5K & 500 & 200 & 10 & 30 & 10 \\
10K & 1000 & 300 & 10 & 30 & 10 \\
50K & 2000 & 500 & 15 & 40 & 10 \\
100K & 3000 & 2000 & 20 & 50 & 10 \\
500K & 3000 & 2000 & 25 & 60 & 10 \\
\bottomrule
\end{tabular}}
\caption{Adaptive configuration scaling by dataset size.}
\label{tab:experimental_config}
\end{table}

All experiments used Claude 3.7 Sonnet via API with consistent base parameters (accuracy threshold 0.70, random state 42, 50 parallel workers). Configuration scales adaptively: label correction sampling from 20\% (1K) to 5\% (10--50K), capped at 3,000; validation from 10\% (small) to 1\% (large), capped at 2,000.

\section{Experimental Results}
\label{app:experimental_results}

\begin{table*}[!htb]
\centering
\scalebox{0.82}{
\footnotesize
\setlength{\tabcolsep}{4pt}
\begin{tabular}{lrrrrrrrr}
\toprule
Dataset & Size & TM & Train & Total & Init & Detail & Hier & Iter \\
\midrule
Ag News & 1K & 24.4s & 4.4m & 10.2m & 63 & 72 & 60 & 5 \\
Ag News & 5K & 55.2s & 7.2m & 18.4m & 53 & 78 & 82 & 6 \\
Ag News & 10K & 1.4m & 12.6m & 25.9m & 50 & 72 & 78 & 7 \\
Ag News & 50K & 3.0m & 28.8m & 55.1m & 56 & 71 & 78 & 7 \\
\midrule
Dbpedia & 1K & 18.7s & 1.8m & 5.5m & 60 & 75 & 86 & 2 \\
Dbpedia & 5K & 1.5m & 2.0m & 6.3m & 80 & 80 & 86 & 1 \\
Dbpedia & 10K & 1.2m & 3.2m & 7.1m & 70 & 70 & 90 & 1 \\
Dbpedia & 50K & 3.2m & 19.4m & 37.7m & 51 & 80 & 85 & 4 \\
Dbpedia & 100K & 6.3m & 13.4m & 26.9m & 73 & 73 & 90 & 1 \\
Dbpedia & 500K & 5.2m & 18.2m & 57.5m & 62 & 72 & 62 & 3 \\
\midrule
Reddit & 1K & 16.2s & 5.2m & 9.3m & 94 & 94 & --- & 7 \\
Reddit & 5K & 43.9s & 1.9m & 4.9m & 96 & 96 & 91 & 1 \\
Reddit & 10K & 1.2m & 3.2m & 7.1m & 98 & 98 & 99 & 1 \\
Reddit & 50K & 2.1m & 12.5m & 18.0m & 98 & 98 & 100 & 1 \\
\midrule
Sentiment140 & 1K & 42.1s & 55.0s & 3.6m & 85 & 85 & --- & 1 \\
Sentiment140 & 5K & 1.4m & 15.5m & 27.9m & 46 & 60 & 59 & 11 \\
Sentiment140 & 10K & 2.2m & 23.4m & 38.9m & 27 & 55 & 58 & 11 \\
Sentiment140 & 50K & 5.7m & 2.53h & 3.39h & 40 & 71 & 56 & 23 \\
Sentiment140 & 100K & 11.2m & 6.56h & 9.72h & 56 & 70 & 62 & 33 \\
\bottomrule
\end{tabular}}
\caption{Experimental Results across datasets.
TM = Topic Modeling, Train = Training time,
Total = End-to-end time.
Init = Initial accuracy,
Detail = Final detailed accuracy (last iteration),
Hier = Hierarchical accuracy (after topic merging).
All accuracies are LLM-judged label accuracy (\%). Init = Detail where the first accuracy check passed and no refinement ran. Sentiment140 1K ends with a single topic. Reddit rows are synthetic and analyzed in Appendix~\ref{sec:reddit_appendix}.}
\label{tab:experimental_results}
\end{table*}

\begin{table}[H]
\centering
\scalebox{0.82}{
\begin{tabular}{lc}
\toprule
Metric & Value \\
\midrule
Experiments & 19 \\
Dataset Sizes & 1,000 -- 500,000 \\
Avg Initial Accuracy & 63.7\% \\
Avg Final Accuracy & 76.5\% \\
Avg Improvement & +12.8 points \\
Avg Iterations & 6.4 \\
\bottomrule
\end{tabular}}
\caption{Summary statistics across all 19 experiments (4 datasets, including synthetic Reddit)}
\label{tab:summary_stats}
\end{table}

\textbf{Dataset Characteristics}: Performance varies with text structure. DBpedia (well-structured Wikipedia abstracts) achieved consistent 70--90\% accuracy with fast convergence. AG News required 5--7 refinement cycles due to overlapping news categories. Sentiment140 1K ends with a single topic and passes the first accuracy check, so no refinement runs. Sentiment140 otherwise presented the greatest challenge---very short texts (140 characters) with high linguistic noise caused extreme topic fragmentation (38--112 baseline topics), requiring 11--33 iterations for mid-to-large datasets. At 5K--10K scales, the active learning loop exhausted its unlabeled correction pool before reaching the 70\% accuracy target: with dozens of micro-topics, the available samples were consumed before sufficient per-topic training data accumulated. We retain the non-converged Sentiment140 5K Subtopics results (105 topics, 63.5\% accuracy) rather than forcing convergence through aggressive topic reduction; forcing convergence via raised noise thresholds collapses topics into catch-all categories (one topic absorbing 90\% of documents) and \emph{decreases} TAS from 5.72 to 4.95 (see Appendix~\ref{app:accuracy_tas_tradeoff}). Larger samples (50K--100K) converged successfully at 70--71\%, confirming that the bottleneck is sample-per-topic density rather than inherent signal quality. Sentiment140 showed strong improvement (+18pp average) despite challenging short-text characteristics. Processing times scale sub-linearly for well-structured corpora, whereas noisy short-text domains scale worse (Sentiment140 100K required 9.7 hours and 33 iterations due to extreme topic fragmentation), highlighting the importance of domain-adaptive configuration.

\FloatBarrier
\section{Baseline Accuracy Comparison}
\label{app:baseline_comparison}

\begin{table*}[!htb]
\centering
\scalebox{0.82}{
\footnotesize
\setlength{\tabcolsep}{3pt}
\begin{tabular}{l r | r r r r r | r r r r r | r}
\toprule
& & \multicolumn{5}{c|}{\textbf{LLM-Judged Label Accuracy (\%)}} & \multicolumn{5}{c|}{\textbf{Topic Count}} & \\
\textbf{Dataset} & \textbf{Size} & \textbf{w/o AL} & \textbf{BERTopic} & \textbf{TnT-LLM} & \textbf{ATLAS} & \textbf{$\Delta$} & \textbf{w/o AL} & \textbf{BERTopic} & \textbf{TnT-LLM} & \textbf{ATLAS} & \textbf{$\Delta$} & \textbf{Iter} \\
\midrule
AG News & 1K & 70.0 & 27.0 & \textbf{98.0} & 72.0 & +2.0 & 17 & 5 & 7 & 5 & -12 & 5 \\
AG News & 5K & 56.0 & 10.0 & \textbf{93.5} & 82.0 & +26.0 & 53 & 20 & 7 & 27 & -26 & 6 \\
AG News & 10K & 56.0 & 18.7 & \textbf{93.7} & 78.0 & +22.0 & 31 & 102 & 8 & 26 & -5 & 7 \\
AG News & 50K & 60.6 & -- & -- & 78.0 & +17.4 & 77 & -- & -- & 52 & -25 & 7 \\
\midrule
DBpedia & 1K & 67.0 & 10.0 & \textbf{90.0} & 86.0 & +19.0 & 16 & 8 & 11 & 5 & -11 & 2 \\
DBpedia & 5K & 79.0 & 9.0 & \textbf{83.0} & 86.0 & +7.0 & 48 & 15 & 10 & 20 & -28 & 1 \\
DBpedia & 10K & 71.0 & 55.3 & \textbf{89.0} & 90.0 & +19.0 & 37 & 11 & 11 & 12 & -25 & 1 \\
DBpedia & 50K & 50.8 & -- & -- & 85.0 & +34.2 & 40 & -- & -- & 39 & -1 & 4 \\
DBpedia & 100K & 77.7 & -- & -- & 90.0 & +12.3 & 51 & -- & -- & 35 & -16 & 1 \\
\midrule
Sent140 & 1K & 52.0 & 69.0 & \textbf{91.0} & 85.0 & +33.0 & 38 & 16 & 7 & 1 & -37 & 1 \\
Sent140 & 5K & 61.0 & 65.0 & \textbf{89.0} & 63.5 & +2.5 & 80 & 48 & 7 & 28 & -52 & 11 \\
Sent140 & 10K & 39.0 & 59.7 & \textbf{85.3} & 58.3 & +19.3 & 67 & 59 & 6 & 31 & -36 & 11 \\
Sent140 & 50K & 50.4 & -- & -- & 71.0 & +20.6 & 93 & -- & -- & 56 & -37 & 23 \\
Sent140 & 100K & 56.1 & -- & -- & 70.1 & +14.0 & 112 & -- & -- & 64 & -48 & 33 \\
\midrule
\multicolumn{2}{l|}{\textbf{Average}} & \textbf{60.5\%} & \textbf{36.0\%} & \textbf{90.3\%} & \textbf{78.2\%} & \textbf{+17.7} & & & & & & \\
\bottomrule
\end{tabular}}
\caption{Baseline comparison (Reddit excluded; see Appendix~\ref{sec:reddit_appendix}).
\textbf{w/o AL} = ATLAS Phase 1 only: pre-trained embeddings, BERTopic clustering, LLM labeling, T5 model training on noisy labels, and model prediction---without iterative active learning refinement.
\textbf{BERTopic} = Vanilla BERTopic with default embeddings.
\textbf{TnT-LLM} = Official implementation.
\textbf{ATLAS} = Full pipeline with active learning (Mid-level resolution, where the label set is smaller than for w/o AL, see topic counts; each method is judged against its own label set).
\textbf{$\Delta$} = improvement from w/o AL to ATLAS.
-- = not evaluated at this scale. Accuracy is agreement with the labeling LLM, not with humans or gold labels. Sent140 1K ends with a single topic, so its accuracy is not informative.}
\label{tab:baseline_comparison}
\end{table*}

\FloatBarrier
\section{Gold-Label Clustering Metrics}
\label{app:gold_label}

\begin{table*}[!htb]
\centering
\scalebox{0.75}{
\footnotesize
\begin{tabular}{llrrrrr}
\toprule
\textbf{Method} & \textbf{Level} & \textbf{Purity} & \textbf{ARI} & \textbf{NMI} & \textbf{F1} & \textbf{K} \\
\midrule
BERTopic Pure & -- & 0.550 & 0.268 & 0.457 & 0.311 & 26.8 \\
\midrule
ATLAS & Subtopics & 0.808 & 0.297 & 0.495 & 0.132 & 59.8 \\
ATLAS & Mid-level & 0.702 & 0.294 & 0.484 & 0.230 & 16.3 \\
ATLAS & High-level & 0.840 & 0.540 & 0.534 & 0.284 & 9.7 \\
\midrule
TnT-LLM & -- & \textbf{0.824} & \textbf{0.662} & \textbf{0.703} & \textbf{0.455} & 8.5 \\
\bottomrule
\end{tabular}
}
\caption{Gold-label clustering metrics averaged across 6 experiments (AG News and DBpedia 1K/5K/10K). \textbf{TnT-LLM} achieves best clustering alignment (ARI 66.2\%, NMI 70.3\%, F1 45.5\%) with 8.5 avg topics matching ground-truth granularity (AG News: 4, DBpedia: 14). \textbf{ATLAS High-level} is competitive (ARI 54.0\%, NMI 53.4\%) with 9.7 topics, showing the hierarchical consolidation approaches TnT-LLM's category-optimized performance. \textbf{ATLAS Subtopics} (59.8 topics) trades clustering metrics for analytical granularity. \textbf{BERTopic Pure} (26.8 topics) performs worst (ARI 26.8\%), validating ATLAS's refinement value. Key insight: ATLAS provides flexible hierarchy---High-level for category matching (competitive with TnT-LLM), Subtopics for drill-down analysis. Standard clustering metrics favor coarse granularity; ATLAS offers both in one system.}
\label{tab:gold_label_comparison}
\end{table*}

TnT-LLM dominates category matching (ARI 66.2\%, NMI 70.3\%) with 8.5 average topics matching ground-truth granularity. ATLAS High-level (9.7 topics, ARI 54.0\%) approaches TnT-LLM at category-level granularity, while ATLAS Subtopics (59.8 topics) provides granular analysis. This validates ATLAS's flexible multi-resolution design.

\textbf{Gold-label summary (full paragraph).} Standard clustering metrics on AG News and DBpedia confirm 84.0\% purity for ATLAS High-level (fraction of documents in each cluster belonging to the majority ground-truth class). TnT-LLM leads category matching (ARI 66.2\%) with 8.5 topics matching ground-truth; ATLAS High-level (ARI 54.0\%, 9.7 topics) approaches this when consolidated, while ATLAS Subtopics (59.8 topics) provides granular analysis---validating the flexible multi-resolution design. TnT-LLM leads ARI as expected for 8.5 vs 59.8 topics, because the gold classes are broad (4 for AG News, 14 for DBpedia).

\textbf{Topic counts versus ground-truth categories.} Traditional evaluation focuses on matching ground-truth category counts, but practitioners often need finer granularity. ATLAS consistently discovers finer-grained topics than ground-truth category counts, revealing structure within broad labels. For AG News (4 ground-truth categories), ATLAS discovers 30--475 topics (scaling with dataset size); for DBpedia (14 categories), 15--804 topics; for Sentiment140 (2 sentiment classes), 105--407 topics---demonstrating that even binary-labeled corpora contain rich thematic structure. Baseline comparisons are limited to $\leq$10K scales; large-scale results demonstrate ATLAS scalability without direct baseline comparison.

\FloatBarrier
\section{Multi-LLM Actionability: Per-Dataset Results}
\label{app:multi_llm_detailed}

Figure~\ref{fig:tas_comparison} plots, for each dataset, one point per method and scale (labels indicate dataset size); ATLAS Subtopics is the primary configuration and all methods use document-based evaluation for consistent comparison. Mid-level and High-level provide coarser alternatives for users preferring fewer topics.

\begin{table*}[!htb]
\centering
\scalebox{0.72}{
\footnotesize
\setlength{\tabcolsep}{3pt}
\begin{tabular}{llrcccc}
\toprule
\textbf{Dataset} & \textbf{Method} & \textbf{\#Topics} & \textbf{Gran} & \textbf{Action} & \textbf{Coher} & \textbf{TAS} \\
\midrule
AG News 1K & ATLAS Subtopics & 30 & 1.96 & 2.00 & 2.14 & \textbf{6.11} \\
 & ATLAS Mid-level & 5 & 0.98 & 1.49 & 1.62 & 4.09 \\
 & TnT-LLM & 7 & 1.63 & 2.02 & 2.34 & 5.99 \\
 & BERTopic & 5 & 1.51 & 0.87 & 0.93 & 3.31 \\
\midrule
AG News 5K & ATLAS Subtopics & 105 & 2.22 & 2.32 & 2.47 & \textbf{7.01} \\
 & ATLAS Mid-level & 27 & 1.98 & 2.30 & 2.26 & 6.53 \\
 & ATLAS High-level & 9 & 1.68 & 2.20 & 2.13 & 6.01 \\
 & TnT-LLM & 7 & 1.48 & 2.08 & 2.29 & 5.85 \\
 & BERTopic & 20 & 1.22 & 0.42 & 0.13 & 1.77 \\
\midrule
AG News 10K & ATLAS Subtopics & 122 & 2.13 & 2.05 & 2.16 & \textbf{6.34} \\
 & ATLAS Mid-level & 26 & 1.91 & 2.14 & 2.16 & 6.21 \\
 & ATLAS High-level & 9 & 1.59 & 1.94 & 1.90 & 5.43 \\
 & TnT-LLM & 8 & 1.47 & 1.81 & 2.20 & 5.47 \\
 & BERTopic & 102 & 1.26 & 0.47 & 0.22 & 1.95 \\
\midrule
DBpedia 1K & ATLAS Subtopics & 15 & 1.36 & 2.11 & 2.40 & \textbf{5.87} \\
 & ATLAS Mid-level & 5 & 1.09 & 1.78 & 2.07 & 4.93 \\
 & TnT-LLM & 11 & 1.41 & 2.08 & 2.07 & 5.56 \\
 & BERTopic & 8 & 0.56 & 0.28 & 0.32 & 1.15 \\
\midrule
DBpedia 5K & ATLAS Subtopics & 45 & 1.89 & 2.20 & 2.28 & \textbf{6.37} \\
 & ATLAS Mid-level & 20 & 1.47 & 2.11 & 2.32 & 5.90 \\
 & ATLAS High-level & 8 & 1.10 & 1.81 & 2.07 & 4.97 \\
 & TnT-LLM & 7 & 1.10 & 1.46 & 1.43 & 3.98 \\
 & BERTopic & 15 & 0.42 & 0.07 & 0.14 & 0.64 \\
\midrule
DBpedia 10K & ATLAS Subtopics & 37 & 1.92 & 2.08 & 2.02 & \textbf{6.02} \\
 & ATLAS Mid-level & 12 & 1.42 & 2.09 & 2.19 & 5.70 \\
 & TnT-LLM & 11 & 1.53 & 2.05 & 1.95 & 5.53 \\
 & BERTopic & 11 & 1.27 & 1.91 & 2.07 & 5.25 \\
\midrule
Sent140 5K & ATLAS Subtopics & 105 & 1.88 & 1.79 & 2.05 & \underline{5.72} \\
 & ATLAS Mid-level & 25 & 1.54 & 1.74 & 1.88 & 5.17 \\
 & ATLAS High-level & 9 & 1.25 & 1.52 & 1.53 & 4.30 \\
 & TnT-LLM & 7 & 1.48 & 1.81 & 2.02 & 5.30 \\
 & BERTopic & 48 & 1.93 & 1.82 & 2.10 & \textbf{5.86} \\
\midrule
Sent140 10K & ATLAS Subtopics & 158 & 1.89 & 1.87 & 2.05 & \underline{5.81} \\
 & ATLAS Mid-level & 31 & 1.68 & 1.96 & 1.95 & 5.59 \\
 & ATLAS High-level & 9 & 1.46 & 1.74 & 1.69 & 4.89 \\
 & TnT-LLM & 6 & 1.36 & 1.78 & 1.93 & 5.06 \\
 & BERTopic & 59 & 2.05 & 1.85 & 2.08 & \textbf{5.98} \\
\midrule
\midrule
\textbf{Average} & ATLAS Subtopics & 617 & 1.98 & 2.02 & 2.17 & \textbf{6.17} \\
 & ATLAS Mid-level & 151 & 1.66 & 2.02 & 2.09 & 5.77 \\
 & ATLAS High-level & 44 & 1.42 & 1.84 & 1.86 & 5.12 \\
 & TnT-LLM & 64 & 1.44 & 1.91 & 2.03 & 5.38 \\
 & BERTopic & 268 & 1.49 & 1.05 & 1.05 & 3.59 \\
\bottomrule
\end{tabular}}
\caption{Multi-LLM topic actionability evaluation (documents-only, noise topics excluded). Three LLMs (Claude Sonnet 4.6, Llama 4 Maverick, GLM 5) $\times$ 3 prompt variations per dimension. Scores: Granularity, Actionability, Coherence (0--3 each); TAS = sum (0--9). ATLAS Subtopics achieves highest TAS in 6 of 8 configurations; on Sentiment140, BERTopic edges it but ATLAS Subtopics ranks 2nd within 0.2 TAS points (underlined). \textbf{Bold} = best, \underline{underline} = 2nd within 0.2 TAS.}
\label{tab:multi_llm_actionability}
\end{table*}

\begin{table}[H]
\centering
\scalebox{0.82}{
\begin{tabular}{lrrr}
\toprule
Dimension & Krippendorff's $\alpha$ & Fleiss' $\kappa$ & ICC \\
\midrule
Granularity & 0.452 & 0.226 & 0.514 \\
Actionability & 0.622 & 0.213 & 0.664 \\
Coherence & 0.532 & 0.362 & 0.584 \\
\midrule
\textbf{Average} & \textbf{0.535} & \textbf{0.267} & \textbf{0.587} \\
\bottomrule
\end{tabular}}
\caption{Inter-Rater Reliability Metrics Across Dimensions}
\label{tab:inter_rater_reliability}
\end{table}
\FloatBarrier

\subsection{TAS Evaluation Prompts}
\label{app:tas_prompts}

Each topic is evaluated by 3 LLMs using 3 prompt variations per dimension (9 evaluations per topic per dimension). The three evaluator LLMs are: (1) Claude Sonnet 4.6 \citep{anthropic2024claude}; (2) Llama 4 Maverick \citep{meta2024llama4}; and (3) GLM 5 \citep{zai2025glm5}. Two of the three models are from model families other than the labeler, reducing single-model bias. Each evaluator is queried at temperature~0.1, \texttt{max\_tokens}~250, with up to 10 retries; scores are parsed via regular expression (responses that fail to parse, ${<}1\%$, are dropped). Per topic and dimension, the 9 scores (3 LLMs $\times$ 3 prompts) are mean-aggregated; for Krippendorff's $\alpha$, each of these 9 LLM-prompt combinations is a rater over topics. Each topic is represented by 50 documents truncated to 150 characters: the 50 highest-confidence documents for ATLAS but the first 50 assigned documents for the baselines. TnT-LLM's LLM classification gives no per-document confidence, and BERTopic stores only three representative documents per topic (a fixed library limit; it describes them as an approximation computed from a sample of topic documents by keyword overlap), so the baselines use their first 50 assigned documents, while ATLAS's T5 gives a confidence per document and we used its most representative ones. All prompts show these documents, and we did not test whether this choice changes the scores. Representative prompts:

\begingroup
\setlength{\parskip}{2pt}

\noindent\textbf{Granularity}:

\textit{Variation 1: ``Rate the specificity of this topic on a 0--3 scale. 0 = too broad to act on, 1 = moderately specific, 2 = focused on a clear sub-area, 3 = highly specific and narrowly scoped. Small, focused topics are valuable---they indicate the model captures fine-grained patterns. Topic: [label]. Representative documents: [samples]. Score:''}

\textit{Variation 2: ``Evaluate the level of specificity for this topic. Score 0 if the topic is so broad it could apply to most documents, 1 if moderately focused, 2 if clearly targeted to a specific sub-domain, 3 if extremely narrow and precise. A topic covering `NFL Football Player Injuries' is more granular than `Sports'. Topic: [label]. Documents: [samples]. Score:''}

\textit{Variation 3: ``How narrowly scoped is this topic? 0 = covers too much ground to be useful, 1 = somewhat focused, 2 = clearly delineated subject area, 3 = pinpoint focus on a specific phenomenon or event. Topic: [label]. Documents: [samples]. Score:''}

\noindent\textbf{Actionability}:

\textit{Variation 1: ``Rate how actionable this topic is for a customer analytics team on a 0--3 scale. 0 = no clear action, 1 = vaguely actionable, 2 = suggests specific investigation, 3 = directly actionable with clear next steps. Topic: [label]. Documents: [samples]. Score:''}

\textit{Variation 2: ``Could a data analyst write a meaningful report about this topic? Score 0 if the topic is too vague to investigate, 1 if it suggests a general area of interest, 2 if it points to specific patterns worth monitoring, 3 if it directly suggests concrete follow-up actions or investigations. Topic: [label]. Documents: [samples]. Score:''}

\textit{Variation 3: ``Rate how useful this topic would be for a customer insights team. 0 = not useful, 1 = minor interest, 2 = clearly worth tracking and investigating, 3 = immediately actionable with obvious next steps. Topic: [label]. Documents: [samples]. Score:''}

\noindent\textbf{Coherence}:

\textit{Variation 1: ``Rate the internal consistency of this topic on a 0--3 scale. 0 = documents are unrelated, 1 = loosely related, 2 = clearly related theme, 3 = tightly coherent with no off-topic documents. Topic: [label]. Documents: [samples]. Score:''}

\textit{Variation 2: ``Do the documents in this topic belong together? Score 0 if the documents seem randomly grouped, 1 if they share a loose theme, 2 if they clearly discuss the same subject area, 3 if every document is tightly on-topic with no outliers. Topic: [label]. Documents: [samples]. Score:''}

\textit{Variation 3: ``Evaluate whether this topic label accurately represents its documents. 0 = label is misleading or documents are unrelated, 1 = weak connection between label and documents, 2 = label captures the main theme well, 3 = label perfectly describes all documents. Topic: [label]. Documents: [samples]. Score:''}

\endgroup

\section{Statistical Significance Tests}
\label{app:significance}

We evaluate significance of TAS differences using Mann-Whitney U tests (non-parametric) and bootstrap confidence intervals across all 8 dataset-scale configurations. The tests pool topics from all configurations and treat them as independent samples (617 ATLAS Subtopics vs 64 TnT-LLM topics), so they should be read together with the per-configuration means of Table~\ref{tab:multi_llm_actionability}: ATLAS Subtopics has a higher TAS than TnT-LLM in all 8 configurations and the highest of all methods in 6 of 8. Noise topics are excluded by filtering any topic whose label contains ``noise'' (case-insensitive). All evaluations use document-based scoring only.

\begin{table}[H]
\centering
\scalebox{0.82}{
\footnotesize
\setlength{\tabcolsep}{3pt}
\begin{tabular}{lrcccc}
\toprule
\textbf{Method} & \textbf{n} & \textbf{Mean $\pm$ SD} & \textbf{95\% CI} & \textbf{Median} \\
\midrule
ATLAS Subtopics & 617 & $6.17 \pm 1.24$ & [6.07, 6.27] & 6.22 \\
ATLAS Mid-level & 151 & $5.77 \pm 1.23$ & [5.59, 5.95] & 5.89 \\
ATLAS High-level & 44 & $5.12 \pm 1.29$ & [4.80, 5.44] & 5.08 \\
TnT-LLM & 64 & $5.38 \pm 1.22$ & [5.08, 5.68] & 5.56 \\
BERTopic & 268 & $3.59 \pm 2.58$ & [3.26, 3.92] & 2.56 \\
\bottomrule
\end{tabular}}
\caption{TAS summary statistics per method (documents-only, noise excluded). $n$ = total topics evaluated across all datasets.}
\label{tab:method_summary}
\end{table}

\begin{table}[H]
\centering
\scalebox{0.82}{
\footnotesize
\setlength{\tabcolsep}{3pt}
\begin{tabular}{lccc}
\toprule
\textbf{Comparison} & \textbf{MW-U $p$} & \textbf{Cohen's $d$} & \textbf{Effect} \\
\midrule
Subtopics vs TnT-LLM & $<$0.001*** & +0.65 & medium \\
Subtopics vs BERTopic & $<$10$^{-35}$*** & +1.28 & large \\
Subtopics vs Mid-level & 0.001*** & +0.34 & small \\
Subtopics vs High-level & $<$0.001*** & +0.90 & large \\
Mid-level vs TnT-LLM & 0.029* & +0.33 & small \\
High-level vs TnT-LLM & 0.183 & $-$0.22 & n.s. \\
TnT-LLM vs BERTopic & $<$0.001*** & +0.89 & large \\
\bottomrule
\end{tabular}}
\caption{Pairwise significance tests (Mann-Whitney U). * $p{<}0.05$, ** $p{<}0.01$, *** $p{<}0.001$.}
\label{tab:significance}
\end{table}

Sample sizes are unbalanced (ATLAS produces more topics per dataset); per-dataset comparisons show ATLAS winning 6 of 8 configurations. BERTopic's diverse keyword-based labels perform competitively on short noisy text (Sentiment140), where ATLAS's topic fragmentation increases variance. ATLAS's advantage lies in discovering $10\times$ finer-grained topics at competitive per-topic quality. Full per-dataset breakdown in Appendix~\ref{app:multi_llm_detailed}.

\textbf{Bootstrap analysis} (10,000 samples) for ATLAS Subtopics vs TnT-LLM: observed mean difference +0.79, 95\% CI [+0.45, +1.13], $P(\text{ATLAS Subtopics} > \text{TnT-LLM}) = 99.9\%$.

\textbf{Per-dimension}: The advantage is concentrated in granularity ($p{<}0.001$, $d{=}1.49$, large effect). Actionability ($p{=}0.10$, $d{=}0.24$) and coherence ($p{=}0.14$, $d{=}0.23$) show no significant difference---ATLAS matches TnT-LLM's per-topic quality while discovering $10\times$ more topics.

\textbf{Noise filter sensitivity}: We use a narrow filter (topic label contains ``noise'', case-insensitive). A broader filter additionally excluding ``Outlier'', ``Other Categories'', ``Other News'', and ``Other Sports'' (exact match) yields marginally different results, shown below. TnT-LLM is unaffected as it produces no noise-like topics by design (forced assignment to taxonomy categories).

\begin{table}[h]
\centering
\footnotesize
\setlength{\tabcolsep}{3pt}
\begin{tabular}{llccc}
\toprule
\textbf{Method} & \textbf{Filter} & \textbf{n} & \textbf{Mean TAS} & \textbf{TAS$<$3} \\
\midrule
\multirow{2}{*}{ATLAS Subtopics} & Narrow & 617 & 6.17 & 2 \\
 & Broad & 614 & 6.19 & 1 \\
\midrule
\multirow{2}{*}{ATLAS Mid-level} & Narrow & 151 & 5.77 & 2 \\
 & Broad & 148 & 5.84 & 0 \\
\midrule
\multirow{2}{*}{ATLAS High-level} & Narrow & 44 & 5.12 & 0 \\
 & Broad & 44 & 5.12 & 0 \\
\midrule
\multirow{2}{*}{TnT-LLM} & Narrow & 64 & 5.38 & 2 \\
 & Broad & 64 & 5.38 & 2 \\
\midrule
\multirow{2}{*}{BERTopic} & Narrow & 268 & 3.59 & 145 \\
 & Broad & 260 & 3.68 & 137 \\
\bottomrule
\end{tabular}
\caption{Noise filter sensitivity. Narrow = ``noise'' in label; Broad = additionally excludes ``Outlier'', ``Other Categories/News/Sports''. Results are robust to filter choice; main paper uses the narrow filter.}
\label{tab:noise_sensitivity}
\end{table}

\section{Inference Performance}
\label{app:inference_perf}

\begin{table}[H]
\centering
\scalebox{0.82}{
\footnotesize
\setlength{\tabcolsep}{3pt}
\begin{tabular}{lrrrr}
\toprule
Dataset & Size & Avg Inference Time & Throughput & Inference Cost \\
\midrule
AG News & 1K & 25.9s & 139K docs/hr & \$0.18 \\
AG News & 10K & 33.8s & 1.06M docs/hr & \$0.23 \\
AG News & 100K & 104.4s & 3.45M docs/hr & \$0.71 \\
\midrule
DBpedia & 1K & 25.0s & 144K docs/hr & \$0.17 \\
DBpedia & 10K & 35.5s & 1.01M docs/hr & \$0.24 \\
DBpedia & 100K & 140.6s & 2.56M docs/hr & \$0.96 \\
DBpedia & 500K & 382.2s & 4.71M docs/hr & \$2.60 \\
\midrule
Sentiment140 & 1K & 24.2s & 149K docs/hr & \$0.16 \\
Sentiment140 & 10K & 32.0s & 1.13M docs/hr & \$0.22 \\
Sentiment140 & 100K & 106.2s & 3.39M docs/hr & \$0.72 \\
\bottomrule
\end{tabular}}
\caption{Inference performance on 8$\times$V100 cloud instance (\$24.48/hr). Throughput reaches 4--5M docs/hr for large datasets; small-dataset costs are dominated by model loading overhead (\textasciitilde20s). At production scale ($\geq$100K), inference cost averages \$0.000005/document.}
\label{tab:inference_performance}
\end{table}

\section{Hierarchical Topic Organization}
\label{app:hierarchical}

The optional hierarchical phase groups subtopics into higher-level categories. The algorithm: (1) presents all Phase 2 topic labels to the LLM with representative documents; (2) asks the LLM to propose a grouping into $K_{\text{high}}$ high-level categories (configurable, default 10); (3) maps each subtopic to a parent category via a single LLM call. This is not iterative. Results are inconsistent: DBpedia improved (70\% $\rightarrow$ 90\% for 10K) while AG News degraded (72\% $\rightarrow$ 60\% for 1K), likely due to merging semantically adjacent but distinct news subtopics. We recommend using detailed Phase 2 labels as primary output, applying hierarchical organization only when specifically required. Hierarchical evaluation metrics (e.g., tree-based coherence, depth-weighted NMI) are not computed; merged labels use the same TAS framework as flat topics.

\subsection{Topic Hierarchy Example: AG News 5K}
\label{app:topic_hierarchy_example}

Table~\ref{tab:hierarchy_comparison} compares topic outputs across methods on AG News 5K. TnT-LLM produces 7 broad categories. BERTopic produces 20 topics with noisy labels and a 1,478-document ``Outlier'' bucket. ATLAS provides a 3-level hierarchy: 10 high-level $\rightarrow$ 28 mid-level $\rightarrow$ 106 subtopics. Two branches (Sports, Technology) are shown to illustrate drill-down capability.

\begin{table*}[!htb]
\centering
\footnotesize
\caption{Topic hierarchy comparison on AG News 5K. ATLAS provides 3 resolution levels from a single training run. TnT-LLM and BERTopic produce flat topic lists. Two of ten ATLAS branches shown; full hierarchy has 106 fine-grained topics.}
\label{tab:hierarchy_comparison}
\scalebox{0.72}{
\begin{tabular}{p{2.2cm}p{3.2cm}p{8.5cm}}
\toprule
\textbf{Level} & \textbf{Topic} & \textbf{Subtopics} \\
\midrule
\multicolumn{3}{l}{\textbf{TnT-LLM} (7 flat topics): Sports \& Athletics; Business \& Finance; Technology \& Digital Media;} \\
\multicolumn{3}{l}{Conflict, Security \& Humanitarian; Politics \& Intl Relations; Consumer News \& Retail; Health \& Medicine} \\
\midrule
\multicolumn{3}{l}{\textbf{BERTopic} (20 flat topics): NHL Hockey Lockout (2139); \textit{Outlier} (1478); Afghan Presidential Elections (937);} \\
\multicolumn{3}{l}{Yukos Russian Oil (88); European Football (55); Hurricane Activity (50); \textit{...14 more with 11--32 docs each}} \\
\midrule
\multicolumn{3}{l}{\textbf{ATLAS} (10 high-level $\rightarrow$ 28 mid-level $\rightarrow$ 106 subtopics):} \\
\midrule
High-level (1211) & \multicolumn{2}{l}{\textbf{Sports \& Athletics}} \\
\cmidrule(l){2-3}
 & American Sports (397) & NFL Football (154), College Football (120), NBA Basketball (75), American Football (30), College Basketball (18) \\
 & Baseball \& Hockey (256) & Baseball Playoffs (240), NHL Labor Negotiations (16) \\
 & Soccer (175) & Soccer Championships (43), Soccer Management (38), European Soccer (22), Soccer Player Suspensions (17), \textit{+5 more} \\
 & Tennis \& Golf (135) & Tennis Championships (77), Golf Tournaments (25), Golf Tournament (22), Ryder Cup Golf (11) \\
 & Olympic \& Combat (130) & Olympic Sports (124), Boxing Match (6) \\
 & Cricket \& Racing (118) & Cricket Championships (48), Formula One Racing (44), Cricket Match (15), \textit{+2 more} \\
\midrule
High-level (965) & \multicolumn{2}{l}{\textbf{Technology \& Innovation}} \\
\cmidrule(l){2-3}
 & Business Technology (321) & Tech Companies (292), Telecom Industry (11), Internet Business (7), \textit{+2 more} \\
 & Digital Technology (301) & Mobile Telecommunications (156), Internet Security (82), Digital Music (16), Computer Security (16), \textit{+3 more} \\
 & Science \& Technology (213) & Scientific Discoveries (97), Computer Technology (79), Internet Technology (32), Biometric Technology (5) \\
 & Consumer Technology (130) & Video Game (58), Apple iPod Launch (49), HD DVD Format (14), DVD Format (9) \\
\bottomrule
\end{tabular}}
\end{table*}

\section{Production Considerations}
\label{app:production}

ATLAS is in internal use for topic analysis; details are confidential. Experiments across diverse datasets yield several operational insights:

\begin{itemize}
    \item For heterogeneous datasets (e.g., product reviews), use 50K+ samples to capture domain diversity; for well-structured data, 5--10K suffices
    \item Social media and short-form text require 10--30+ iterations with 50K+ samples to overcome noise and fragmentation
    \item Accuracy thresholds can be set by use case (guidance, not tested: 70--75\% for exploratory analysis, 80\%+ for production systems); all experiments use 70\%
    \item Mid-range sizes (5K--10K) on noisy domains may exhibit a ``valley effect'' with degraded performance---use smaller focused samples or scale to 50K+
    \item Provide domain-specific context to guide LLM components toward appropriate interpretations
    \item For recurring analyses, the system is designed to accommodate concept drift through the mechanism described below (empirical validation is future work)
\end{itemize}

\subsection{Concept Drift Handling}
\label{app:concept_drift}

When new data arrives from a continuing stream, the system begins by loading the previously fine-tuned T5 model and running the Accuracy Validation component on a random sample of the new batch. If accuracy remains above the configured threshold, the existing model is applied directly via batch inference---no LLM calls are needed. If accuracy drops below the threshold (indicating distribution shift or emerging topics), the system automatically resumes the active learning loop of Algorithm~\ref{alg:atlas} (Phase~2): it samples uncertain predictions from the new data, sends them to the Label Correction component for LLM re-examination, and retrains the model on the combined corrected labels. Because the T5 classifier uses open-vocabulary generation, new topic labels discovered during correction are handled without architecture changes. The existing label vocabulary is preserved and extended, maintaining consistency with prior batches while adapting to new patterns.

This mechanism means concept drift is addressed by the same iterative refinement pipeline used during initial training---no separate drift detection or model retraining infrastructure is required. Formal evaluation of drift adaptation (e.g., measuring label stability and accuracy recovery across temporal splits) is left to future work.

\section{Business Drill-Down Example}
\label{app:drilldown}

The business drill-down comparison (Table~\ref{tab:business_drilldown}) shows how ATLAS decomposes TnT-LLM's single ``Business \& Finance'' category into seven actionable subtopics on AG News 1K.

\begin{table}[H]
\centering
\caption{Business Category Drill-Down Comparison on AG News 1K.}
\label{tab:business_drilldown}
\scalebox{0.82}{
\begin{tabular}{llr}
\toprule
\textbf{Method} & \textbf{Topics} & \textbf{Count} \\
\midrule
TnT-LLM & Business \& Finance & 234 \\
\midrule
\multirow{7}{*}{ATLAS} & Oil Prices & 30 \\
 & Financial News & 64 \\
 & Airline Labor Issues & 19 \\
 & Corporate Markets & 13 \\
 & Corporate Acquisition & 9 \\
 & Pharmaceutical Research & 8 \\
 & Corporate Investment & 8 \\
\bottomrule
\end{tabular}}
\end{table}

\section{Accuracy vs.\ Topic Quality Tradeoff}
\label{app:accuracy_tas_tradeoff}

For noisy short-text corpora at mid-scale, there is a tradeoff between classifier accuracy and topic quality. On Sentiment140 5K, the system discovers ${\sim}100$ fine-grained topics but the T5 classifier cannot reach the 70\% accuracy threshold with only ${\sim}50$ documents per topic. We investigated whether forcing convergence improves downstream topic quality.

\textbf{Experiment}: We tuned BERTopic parameters (\texttt{min\_topic\_size}=20, \texttt{tm\_noise\_threshold}=0.4) to force convergence by reducing discovered topics. We then evaluated both configurations using our multi-LLM TAS framework on Sentiment140 5K and 10K.

\begin{table}[H]
\centering
\scalebox{0.72}{
\small
\begin{tabular}{llcccccc}
\toprule
\textbf{Dataset} & \textbf{Config} & \textbf{Topics} & \textbf{Acc.} & \textbf{G} & \textbf{A} & \textbf{C} & \textbf{TAS} \\
\midrule
5K & Default (non-conv.) & 105 & 63.5\% & 1.88 & 1.79 & 2.05 & \textbf{5.72} \\
5K & Tuned (converged) & 9 & 71.1\% & 1.91 & 1.40 & 1.64 & 4.95 \\
\midrule
10K & Default (non-conv.) & 158 & 61.7\% & 1.89 & 1.87 & 2.05 & \textbf{5.81} \\
10K & Tuned (converged) & 19 & 72.3\% & 1.97 & 1.75 & 1.82 & 5.55 \\
\bottomrule
\end{tabular}}
\caption{Accuracy vs.\ TAS on Sentiment140. Forcing convergence raises classifier accuracy (+7.6pp at 5K) but reduces TAS by 0.26--0.77 points: as fine-grained topics merge into catch-all categories, actionability (1.79$\rightarrow$1.40) and coherence (2.05$\rightarrow$1.64) collapse while granularity is unchanged.}
\label{tab:accuracy_tas_tradeoff}
\end{table}

\textbf{Finding}: Higher classifier accuracy does not imply better topic quality. The non-converged configurations produce more granular, actionable topics---the LLM-generated labels remain high-quality even when the T5 classifier cannot perfectly reproduce them at scale. This occurs because the active learning loop discovers 1.3--3.9$\times$ more fine-grained topics than BERTopic's initial clustering (Table~\ref{tab:topic_growth}), and these topics retain their LLM-assigned labels regardless of classifier convergence. We retain the non-converged results throughout this paper, as users benefit from the richer topic structure for exploratory analysis. For corpora where convergence is critical, users can increase dataset size (50K+ converges reliably) or accept coarser topics via the tuning parameters above.

\begin{table}[H]
\centering
\scalebox{0.82}{
\small
\begin{tabular}{llcccc}
\toprule
\textbf{Dataset} & \textbf{Size} & \textbf{Stage 1} & \textbf{Final} & \textbf{Growth} \\
\midrule
AG News & 1K & 17 & 30 & 1.76$\times$ \\
AG News & 5K & 53 & 105 & 1.98$\times$ \\
AG News & 10K & 31 & 122 & 3.94$\times$ \\
DBpedia & 1K & 16 & 15 & 0.94$\times$ \\
DBpedia & 5K & 48 & 45 & 0.94$\times$ \\
DBpedia & 10K & 37 & 37 & 1.00$\times$ \\
Sent140 & 5K & 79 & 105 & 1.33$\times$ \\
Sent140 & 10K & 67 & 158 & 2.36$\times$ \\
Sent140 & 50K & 93 & 297 & 3.19$\times$ \\
Sent140 & 100K & 112 & 407 & 3.63$\times$ \\
\bottomrule
\end{tabular}}
\caption{Topic discovery: Stage 1 (BERTopic + LLM labeling) vs.\ Final (after active learning). Active learning discovers 1.3--3.9$\times$ more topics on AG News and Sentiment140. DBpedia shows no growth as its encyclopedic categories are already well-separated at Stage 1. Growth ratio increases with dataset size.}
\label{tab:topic_growth}
\end{table}

\textbf{Convergence threshold}: Across all experiments, convergence depends on text quality $\times$ topic density. Well-structured text (news articles, encyclopedia entries) converges at ${\sim}25$+ documents per topic; noisy short-text (tweets) requires ${\sim}90$+ documents per topic. At 5K tweets with ${\sim}100$ discovered topics (${\sim}50$ docs/topic), the corpus falls below the noisy-text threshold regardless of sampling configuration.

\section{LLM API Call Scaling Analysis}
\label{app:llm_calls}

We model TnT-LLM as classifying every document via LLM (its design can also distill the labels into a classifier, which is cheap at inference but fixed to the taxonomy generated at the start; we did not run that variant), requiring $\lceil N/b \rceil$ calls (batch size $b{=}20$). ATLAS uses the LLM only during training, after which a T5 classifier trained on LLM-validated labels handles all documents locally:
\begin{equation}
C_{\text{atlas}} = K + I \cdot \left[\left\lceil \frac{a}{10} \right\rceil + \left\lceil \frac{s}{20} \right\rceil\right] + C_{\text{post}}
\label{eq:llm_calls}
\end{equation}
where $K$ is initial BERTopic clusters (1 call each), $I$ is active learning iterations, $a$ is the accuracy validation sample size (batch 10), $s$ is the label correction sample size (batch 20), and $C_{\text{post}}$ covers topic merging and summary generation. None of these parameters depend on $N$.

\begin{equation}
C_{\text{tnt}} = 2 + \left\lceil \frac{N}{20} \right\rceil
\label{eq:tntllm_calls}
\end{equation}

\begin{table}[H]
\centering
\scalebox{0.82}{
\footnotesize
\setlength{\tabcolsep}{3pt}
\begin{tabular}{llrrrrrr}
\toprule
\textbf{Dataset} & \textbf{N} & \textbf{K} & \textbf{I} & \textbf{C\textsubscript{atlas}} & \textbf{C\textsubscript{tnt}} & \textbf{Ratio} \\
\midrule
AG News & 1K & 10 & 4 & 131 & 52 & 0.4$\times$ \\
AG News & 10K & 29 & 6 & 674 & 502 & 0.7$\times$ \\
AG News & 100K & 50 & 6 & 2,116 & 5,002 & \textbf{2.4$\times$} \\
DBpedia & 1K & 10 & 1 & 56 & 52 & 0.9$\times$ \\
DBpedia & 10K & 30 & 0 & 84 & 502 & \textbf{6.0$\times$} \\
DBpedia & 100K & 50 & 0 & 100 & 5,002 & \textbf{50$\times$} \\
Sent140 & 10K & 67 & 10 & 1,073 & 502 & 0.5$\times$ \\
Sent140 & 100K & 113 & 32 & 8,601 & 5,002 & 0.6$\times$ \\
\midrule
\multicolumn{4}{l}{\textit{Projected (AG News config)}} \\
& 1M & -- & 6 & 2,116 & 50,002 & \textbf{24$\times$} \\
& 5M & -- & 6 & 2,116 & 250,002 & \textbf{118$\times$} \\
\bottomrule
\end{tabular}}
\caption{LLM API calls: ATLAS vs TnT-LLM. Ratio $>1\times$ = ATLAS cheaper. For noisy text, TnT-LLM and BERTopic assign broad labels or noise; ATLAS invests more iterations to extract granular signal, increasing training calls but producing finer topics. Subsequent batches require zero LLM calls.}
\label{tab:llm_calls}
\end{table}

\textbf{Key insight}: ATLAS training cost is bounded regardless of $N$---the trained model processes subsequent batches with zero LLM calls. For highly noisy domains (e.g., tweets), where TnT-LLM and BERTopic classify documents into broad categories or noise, ATLAS invests additional iterations to extract granular topical signal---a one-time cost that yields finer-grained topics.

\section{Hardware Cost Comparison}
\label{app:hardware}

Table~\ref{tab:hardware_comparison} compares training compute costs across GPU hardware generations. Training time estimates are based on a measured 58-minute T5 training baseline on an 8$\times$V100 node, scaled by approximate relative throughput per GPU generation. LLM API costs (75\% of total training cost) are hardware-independent.

\begin{table}[H]
\centering
\scalebox{0.82}{
\footnotesize
\begin{tabular}{llcrr}
\toprule
Hardware & GPUs & Time & \$/hr & Cost \\
\midrule
8$\times$V100 & 8$\times$V100 & 58m & \$24.48 & \$23.66 \\
8$\times$A100 & 8$\times$A100 & $\sim$23m & \$32.77 & \$12.56 \\
8$\times$H100 & 8$\times$H100 & $\sim$13m & \$55.00 & \$11.92 \\
8$\times$H200 & 8$\times$H200 & $\sim$12m & \$63.30 & \$12.66 \\
\bottomrule
\end{tabular}}
\caption{GPU compute cost per T5 training run (on-demand cloud pricing). Training time scales inversely with GPU throughput. A100 and H100 offer 47--50\% compute savings over V100; LLM API costs (75\% of total) are unchanged. Prices are approximate and vary by cloud provider, region, and commitment level.}
\label{tab:hardware_comparison}
\end{table}

The key insight is that LLM API costs dominate total training cost, so hardware upgrades yield moderate total savings (e.g., 10K dataset: \$36 on V100 $\rightarrow$ \$32 on A100, an 11\% reduction). The larger impact is on inference for subsequent batches at scale: 5M-document inference drops from \$26 (V100) to \$14 (A100), a 46\% reduction.

\subsection{Full Cost Breakdown}
\label{app:cost_full}

Table~\ref{tab:cost_full} gives the full cost comparison, including the subsequent-batch rows that are omitted from the compact Table~\ref{tab:cost_comparison}. All costs are estimates based on current API and cloud GPU pricing, which fluctuate; the current implementation is not fully optimized and further cost reductions are possible. Break-even occurs at the second batch: subsequent batches require only T5 inference with no LLM calls. The 5M column is a projection (largest experiment: 500K).

\begin{table}[H]
\centering
\scalebox{0.82}{
\footnotesize
\setlength{\tabcolsep}{2pt}
\begin{tabular}{lrrr}
\toprule
Approach & 10K & 100K & 5M (proj.) \\
\midrule
\textbf{ATLAS (first batch)} & & & \\
Training & \$36\,[\$32] & \$175\,[\$155] & \$185\,[\$164] \\
Inference & \$0.23\,[\$0.12] & \$0.71\,[\$0.38] & \$26\,[\$14] \\
\textbf{Total} & \textbf{\$36}\,[\$32] & \textbf{\$176}\,[\$155] & \textbf{\$211}\,[\$178] \\
\midrule
\textbf{ATLAS (subsequent)} & & & \\
Inference only & \$0.23\,[\$0.12] & \$0.71\,[\$0.38] & \$26\,[\$14] \\
\midrule
\textbf{Direct LLM (1-vote)} & & & \\
Per batch & \$30 & \$300 & \$15,000 \\
\midrule
\textbf{Direct LLM (3-vote)} & & & \\
Per batch & \$90 & \$900 & \$45,000 \\
\bottomrule
\end{tabular}}
\caption{Full cost comparison: ATLAS vs per-document LLM labeling. Training is one-time; subsequent batches use only inference. For 5M documents (a projection), ATLAS is 71--213$\times$ cheaper than per-document LLM labeling. Costs computed on 8$\times$V100 cloud instance (\$24.48/hr); brackets show estimated cost on 8$\times$A100 instance (\$32.77/hr). The direct-LLM rows assume Claude 3.7 Sonnet list pricing (\$3 / \$15 per 1M input / output tokens), about \$0.003 per document. Hardware comparison in Table~\ref{tab:hardware_comparison}; inference throughput in Appendix~\ref{app:inference_perf}.}
\label{tab:cost_full}
\end{table}

\section{Human Validation Details}
\label{app:human_validation}

We conducted three human validation studies using a cloud-based crowdsourcing platform with a public workforce.

\subsection{Study 1: Per-Topic Quality (Likert Rating)}

Table~\ref{tab:human_method} shows method-level results from 600 topics rated by 3 crowd workers each.

\begin{table}[H]
\centering
\scalebox{0.82}{
\begin{tabular}{lcccccc}
\toprule
\textbf{Method} & \textbf{n} & \textbf{H\_Gran} & \textbf{H\_Act} & \textbf{H\_Coh} & \textbf{H\_TAS} & \textbf{L\_TAS} \\
\midrule
ATLAS Subtopics & 285 & 1.38 & 1.38 & 1.72 & \textbf{4.47} & 6.21 \\
TnT-LLM & 65 & 1.34 & 1.30 & 1.82 & 4.46 & 5.38 \\
ATLAS High-level & 31 & 1.29 & 1.32 & 1.83 & 4.44 & 4.91 \\
ATLAS Mid-level & 102 & 1.34 & 1.23 & 1.81 & 4.38 & 5.76 \\
BERTopic & 117 & 1.46 & 1.02 & 1.39 & 3.87 & 3.71 \\
\bottomrule
\end{tabular}}
\caption{Human (H) vs LLM (L) evaluation by method. 600 topics, 3 workers each, 0--3 scale per dimension. Human TAS = sum of 3 dimensions. ATLAS Subtopics and TnT-LLM are statistically indistinguishable ($p{=}0.88$); both significantly outperform BERTopic ($p{<}0.001$, $d{=}0.53$).}
\label{tab:human_method}
\end{table}

The flat-list result (Study 2) confirms per-topic quality parity between ATLAS and TnT-LLM. A qualitative drill-down example is in Appendix~\ref{app:drilldown}.

\textbf{Score compression}: Human scores cluster in the 3--5 range (67\% of 0--9 scale) while LLM scores use the full range (0--8.4). This is a known phenomenon in crowd annotation of subjective tasks \citep{hoyle2021automated}. LLMs provide finer-grained discrimination; humans confirm the comparative ranking. At the method$\times$dataset level ($n{=}36$), Pearson $r{=}0.77$ ($p{<}0.001$).

\subsection{Study 2: Set-Level Actionability Preference}

Workers viewed all topics from each method as anonymized flat lists (randomized positions) and chose the most actionable set (Table~\ref{tab:flat_preference}).

\begin{table}[H]
\centering
\scalebox{0.72}{
\begin{tabular}{lccc}
\toprule
\textbf{Dataset} & \textbf{ATLAS} & \textbf{TnT-LLM} & \textbf{BERTopic} \\
\midrule
AG News (3 scales) & 0 & \textbf{3} & 0 \\
DBpedia (3 scales) & \textbf{3} & 0 & 0 \\
Sentiment140 (2 scales) & \textbf{1} & 1 & 0 \\
\midrule
\textbf{Total} & \textbf{4/8} & \textbf{4/8} & \textbf{0/8} \\
\bottomrule
\end{tabular}}
\caption{Set-level actionability preference (flat lists). 5 workers per HIT, majority vote. ATLAS preferred on 52.5\% of individual votes. ATLAS dominates diverse data; TnT-LLM wins well-structured news.}
\label{tab:flat_preference}
\end{table}

\subsection{Study 3: Granularity Preference (Emerging-Issue Detection)}

Granularity is inherently a set-level, comparative property that is difficult to assess via absolute Likert ratings \citep{hoyle2021automated, chang2009reading}. We designed a task-based evaluation: workers were shown topic sets from all methods and asked which system would best help catch emerging issues (e.g., a disease outbreak or product recall) before they become widespread. This framing directly tests the practical value of fine-grained topics.

\begin{table}[H]
\centering
\scalebox{0.82}{
\begin{tabular}{lcccc}
\toprule
\textbf{Dataset} & \textbf{ATLAS} & \textbf{TnT-LLM} & \textbf{BERTopic} & \textbf{Same} \\
\midrule
AG News 1K & \textbf{5} & 0 & 0 & 0 \\
AG News 5K & \textbf{5} & 0 & 0 & 0 \\
AG News 10K & \textbf{3} & 2 & 0 & 0 \\
DBpedia 1K & 0 & 2 & 1 & 2 \\
DBpedia 5K & \textbf{2} & 2 & 1 & 0 \\
DBpedia 10K & \textbf{4} & 0 & 1 & 0 \\
Sent140 5K & \textbf{4} & 0 & 0 & 1 \\
Sent140 10K & 1 & 0 & \textbf{4} & 0 \\
\midrule
\textbf{Wins} & \textbf{5/8} & 0/8 & 1/8 & 2/8\textsuperscript{\dag} \\
\textbf{Votes} & \textbf{24/40} & 6/40 & 7/40 & 3/40 \\
\bottomrule
\end{tabular}}
\caption{Emerging-issue detection preference (3-way). Workers saw anonymized topic sets from all three methods (randomized positions, 5 workers per HIT) and selected which system would catch emerging issues fastest. ATLAS preferred in 5/8 datasets with 60\% of individual votes; BERTopic wins 1 (Sent140 10K) and 2 are ties. \textsuperscript{\dag}DBpedia 1K and 5K had no majority winner (tie).}
\label{tab:emerging_preference}
\end{table}

In a separate head-to-head comparison (ATLAS vs TnT-LLM only, 8 datasets, 5 workers each), ATLAS was preferred 7/8 (77.5\% of individual votes). The advantage is structural: ATLAS's specific topics (e.g., ``Bird Flu Outbreak,'' 8 docs) surface emerging issues that are buried in broad labels (e.g., ``Health \& Medicine,'' 900 docs).

\subsection{Multi-LLM Evaluation Validity}

Our evaluation uses a panel of 3 LLMs, two of them from model families other than the labeler, an approach that reduces single-judge bias \citep{verga2024replacing}. Inter-rater reliability ($\alpha{=}0.45{-}0.62$) falls within the range of human-human agreement on topic evaluation ($\alpha{=}0.31{-}0.74$; \citealp{hoyle2025proxann}). LLM-based topic rating outperforms NPMI in correlation with human judgments ($\rho{=}0.59$ vs $0.44$; \citealp{stammbach2023revisiting}), and even the best-performing automated coherence metrics show false discovery rates of roughly 20\% when comparing topic models \citep{hoyle2021automated}, motivating LLM-based evaluation.

\section{Discussion: When ATLAS Adds Value}
\label{app:discussion}

\textbf{When ATLAS Adds Value}: The system is well-suited for organizations with recurring analysis on similar datasets, where model reusability amortizes training investment. Environments requiring deterministic labeling for regulatory compliance or temporal comparisons benefit from reproducible outputs. Applications needing granular subtopic discovery---where analysts ask ``what's happening?'' rather than ``which category?''---leverage the label correction component's refinement capabilities. While the system is designed for production deployment, our evaluation uses public benchmark datasets.

\textbf{Design Tradeoffs}: ATLAS requires initial computational investment (LLM API access during training), making it less suitable for one-time small analyses; trained models then run independently. Users needing coarse categorization ($<$10 categories) may prefer TnT-LLM's taxonomy-driven approach.

\section{Independent Check of the Refinement Loop: Details}
\label{app:loop_check}

Table~\ref{tab:loop_check_full} gives the per-run results behind Table~\ref{tab:loop_check}. The pooled rows (main table and last rows here) cover the \lcNRunsLoop{} of \lcNRuns{} runs of Table~\ref{tab:experimental_results} in which the loop ran (\lcNLoop{} documents); the \lcNRunsNoLoop{} runs that passed the first accuracy check are excluded because their labels are unchanged. AG News 100K is an additional run that is not in Table~\ref{tab:experimental_results}; it is listed for completeness and excluded from all pooled rows. Exact McNemar tests (pointwise) and sign tests (pairwise) on the pooled rows give $p\leq\lcMaxP$ for both judges. \textbf{Data.} The held-out rows are the random accuracy sample of each run, which is never LLM-corrected and never retrained on. \textbf{Labels.} Before is the Phase-1 T5 prediction; after is the final label. For \lcNRunsNoLoop{} runs (DBpedia 5K, 10K, 100K and Sentiment140 1K) the first accuracy check already passed, so the loop did not run, no label changed, and the pairwise comparison is empty. \textbf{Pointwise judgment.} Each judge (Llama 4 Maverick and GLM 5, temperature 0) receives the pipeline's own accuracy prompt (Appendix~\ref{app:semantic_accuracy}) verbatim, with one document and one label per call instead of a batch of 10, and the label set of the whole run (the union of before and after labels, so it is identical for both conditions). The judge is not told whether a label is before or after, and calls are shuffled across rows, conditions and judges. Rows whose label is unchanged are judged once and counted in both conditions. \textbf{Pairwise judgment.} For changed rows only, the judge sees the document and two labels in random order and answers A, B or tie. \textbf{Agreement.} Cohen's $\kappa$ with the pipeline's own judgment is reported on rows where the pipeline-judged label equals the final label (\lcKappaLlama{} for Llama and \lcKappaGlm{} for GLM; \lcKappaN{} rows); no judge call failed. Rows with the filler label ``Noise'' as final label are kept in all tables here. In the main table, accuracy is judged by models other than the labeling LLM, $\Delta$ is computed before rounding (so it can differ by 0.1 from the difference of the rounded columns), dataset rows pool only the runs where the loop ran, and ties make up the remainder of the pairwise comparisons.

\begin{table*}[!htb]
\centering
\footnotesize
\setlength{\tabcolsep}{3.5pt}
\begin{tabular}{lrr|rrrr|rrrr}
\toprule
& & & \multicolumn{4}{c|}{\textbf{Llama 4 Maverick}} & \multicolumn{4}{c}{\textbf{GLM 5}} \\
Run & $n$ & Chg.\% & Before & After & $\Delta$ pp & A/B win & Before & After & $\Delta$ pp & A/B win \\
\midrule
AG News 1K & 100 & 72.0 & 72.0 & 69.0 & $-$3.0 & 54.2/44.4 & 48.0 & 62.0 & +14.0 & 50.0/44.4 \\
AG News 5K & 200 & 62.5 & 61.5 & 76.0 & +14.5 & 76.0/17.6 & 57.5 & 71.5 & +14.0 & 72.8/15.2 \\
AG News 10K & 300 & 72.0 & 56.3 & 77.3 & +21.0 & 65.7/30.1 & 55.7 & 71.0 & +15.3 & 62.5/27.8 \\
AG News 50K & 500 & 62.0 & 57.8 & 71.8 & +14.0 & 69.7/26.5 & 52.4 & 70.4 & +18.0 & 67.4/18.7 \\
AG News 100K$^{\S}$ & 1{,}000 & 71.9 & 62.5 & 76.5 & +14.0 & 75.0/20.6 & 56.2 & 73.7 & +17.5 & 71.1/17.7 \\
\midrule
DBpedia 1K & 100 & 32.0 & 65.0 & 81.0 & +16.0 & 84.4/15.6 & 64.0 & 81.0 & +17.0 & 75.0/18.8 \\
DBpedia 5K$^{\ddagger}$ & 200 & 0.0 & 88.5 & 88.5 & 0.0 & -- & 86.0 & 86.0 & 0.0 & -- \\
DBpedia 10K$^{\ddagger}$ & 300 & 0.0 & 68.7 & 68.7 & 0.0 & -- & 68.7 & 68.7 & 0.0 & -- \\
DBpedia 50K & 500 & 49.2 & 51.6 & 75.6 & +24.0 & 82.9/14.2 & 49.6 & 73.8 & +24.2 & 78.5/13.0 \\
DBpedia 100K$^{\ddagger}$ & 1{,}000 & 0.0 & 83.4 & 83.4 & 0.0 & -- & 84.1 & 84.1 & 0.0 & -- \\
DBpedia 500K & 2{,}000 & 26.2 & 66.2 & 69.6 & +3.5 & 65.1/29.9 & 66.6 & 70.5 & +3.9 & 57.5/29.7 \\
\midrule
Sent140 1K$^{\ddagger}$ & 100 & 0.0 & 78.0 & 78.0 & 0.0 & -- & 58.0 & 58.0 & 0.0 & -- \\
Sent140 5K & 200 & 70.0 & 82.5 & 72.0 & $-$10.5 & 52.9/46.4 & 71.5 & 60.0 & $-$11.5 & 46.4/43.6 \\
Sent140 10K & 300 & 82.7 & 51.7 & 78.0 & +26.3 & 70.2/28.6 & 40.3 & 63.3 & +23.0 & 67.3/19.8 \\
Sent140 50K & 500 & 78.2 & 47.2 & 75.0 & +27.8 & 73.7/23.0 & 29.8 & 58.2 & +28.4 & 68.3/13.8 \\
Sent140 100K & 1{,}000 & 77.2 & 77.1 & 78.0 & +0.9 & 62.8/36.7 & 65.8 & 64.1 & $-$1.7 & 59.1/33.2 \\
\midrule
AG News pooled & 1{,}100 &  & 59.4 & 73.8 & +14.5 & 68.1/27.8 & 53.8 & 70.0 & +16.2 & 65.2/23.4 \\
DBpedia pooled & 2{,}600 &  & 63.3 & 71.2 & +7.9 & 71.4/24.5 & 63.2 & 71.5 & +8.3 & 64.6/24.2 \\
Sent140 pooled & 2{,}000 &  & 66.4 & 76.7 & +10.3 & 65.8/32.8 & 53.6 & 62.1 & +8.6 & 61.6/27.1 \\
Overall (11 runs) & 5{,}700 &  & 63.6 & 73.6 & +10.0 & 67.8/29.5 & 58.0 & 67.9 & +9.9 & 63.2/25.5 \\
\bottomrule
\end{tabular}
\caption{Independent before/after check, all runs. $n$ = held-out random documents (never corrected or trained on); Chg.\% = share whose label differs between the Phase-1 prediction (Before) and the final label (After). Accuracy columns are percentages; A/B win = \% of pairwise comparisons won by After / by Before (changed labels only; the remainder are ties). $^{\ddagger}$The first accuracy check passed, so the loop did not run and no label changed. $^{\S}$Additional run, not in Table~\ref{tab:experimental_results} (its LLM calls are in Table~\ref{tab:llm_calls}); excluded from the pooled rows. Pooled rows cover only the runs of Table~\ref{tab:experimental_results} where the loop ran.}
\label{tab:loop_check_full}
\end{table*}

\section{Reddit Synthetic Dataset Analysis}
\label{sec:reddit_appendix}

The Reddit dataset was synthetically constructed with documents organized by subreddit, making it an easier clustering target. Results should be interpreted as an upper-bound. Reddit experiments showed 94--98\% initial accuracy reaching 94--100\% final, with immediate convergence for 5K+ datasets. The multi-LLM evaluation excludes Reddit. Including these 4 runs (19 experiments in total, Table~\ref{tab:summary_stats}), the average accuracy improvement is +12.8pp rather than +17.7pp, because Reddit starts near ceiling (94--98\%).

\end{document}